\documentclass[letterpaper]{article} 
\usepackage{aaai2027}  
\usepackage[hyphens]{url}  
\usepackage{graphicx} 
\usepackage{natbib}  
\usepackage{caption} 
\usepackage{algorithm}
\usepackage{algorithmic}

\usepackage{newfloat}
\usepackage{listings}
\DeclareCaptionStyle{ruled}{labelfont=normalfont,labelsep=colon,strut=off} 
\floatstyle{ruled}
\newfloat{listing}{tb}{lst}{}
\floatname{listing}{Listing}

\usepackage{booktabs}
\usepackage{multirow}

\title{MemMESC: An Emotional Schema Memory Framework for Multimodal Emotional Support Conversation}
\author {
    Bojun Jin\textsuperscript{\rm 1,\rm 2},
    Geng Tu\textsuperscript{\rm 1},
    Taiyu Niu\textsuperscript{\rm 1},
    Yang Sun\textsuperscript{\rm 3},
    Qianlong Wang\textsuperscript{\rm 4},
    Ruifeng Xu\textsuperscript{\rm 1,\rm 2}\corresponding
}
\affiliations {
    \textsuperscript{\rm 1}Harbin Institute of Technology, Shenzhen, China\\
    \textsuperscript{\rm 2}Shenzhen Loop Area Institute, Shenzhen, China\\
    \textsuperscript{\rm 3}TEG AIPD, Tencent\\
    \textsuperscript{\rm 4}School of Artificial Intelligence, Shenzhen Technology University, Shenzhen, China\\
    bojunjinmail@gmail.com, \{22b951011, 23s051050, yang.sun\}@stu.hit.edu.cn, wangqianlong@sztu.edu.cn, xuruifeng@hit.edu.cn
}

\begin{document}

\maketitle

\begin{abstract}
Multimodal Emotional Support Conversation (MESC) aims to alleviate emotional issues by generating supportive and context-aware responses tailored to the client. Cognitive schema theory suggests that emotional issues are usually shaped by influential past events, significant people, and their interactions, which are gradually revealed throughout long-term conversation histories. However, existing methods typically generate responses based on current or short-term contexts, neglecting the client's long-term historical information. Furthermore, existing dialogue memory frameworks are primarily designed for general open-domain conversations, failing to capture these emotionally influential factors essential for effective MESC. To address these issues, we propose MemMESC, a novel emotional schema memory framework for MESC. We maintain a dynamic emotional schema memory bank (ESM) that organizes the client profile, important relationships, influential events, and their interactions within a coherent network. An ESM manager is trained to select appropriate ESM management skills, acting as guides for LLMs to generate schema-editing actions to update memories. An ESM management optimization module is further introduced to optimize the ESM manager and continuously evolve those ESM management skills, enhancing the system's ESM management capabilities. By retrieving relevant memories from the ESM, the system can produce more context-aware, tailored, and emotionally supportive responses. Extensive experiments on the MESC dataset demonstrate that MemMESC outperforms various baselines, validating its effectiveness.
\end{abstract}

\begin{links}
    \link{Code}{https://github.com/bj-jin/MemMESC}
\end{links}


\section{Introduction}
Emotional issues caused by daily stress are increasingly common, yet timely and convenient emotional support remains scarce. This gap has driven research into Emotional Support Conversation (ESC), where AI systems help users navigate emotional distress through empathetic and supportive multi-turn dialogues by understanding user's emotions and employing appropriate strategies \cite{DBLP:conf/acl/LiuZDSLYJH20}. Recently, Multimodal Emotional Support Conversation (MESC) extends this paradigm by incorporating audio and visual modalities, enabling a more comprehensive understanding of the user state through richer multimodal information \cite{DBLP:journals/tmm/ChuLZNH25}.

\begin{figure}[t!]
    \centering
    \includegraphics[width=0.98\linewidth]{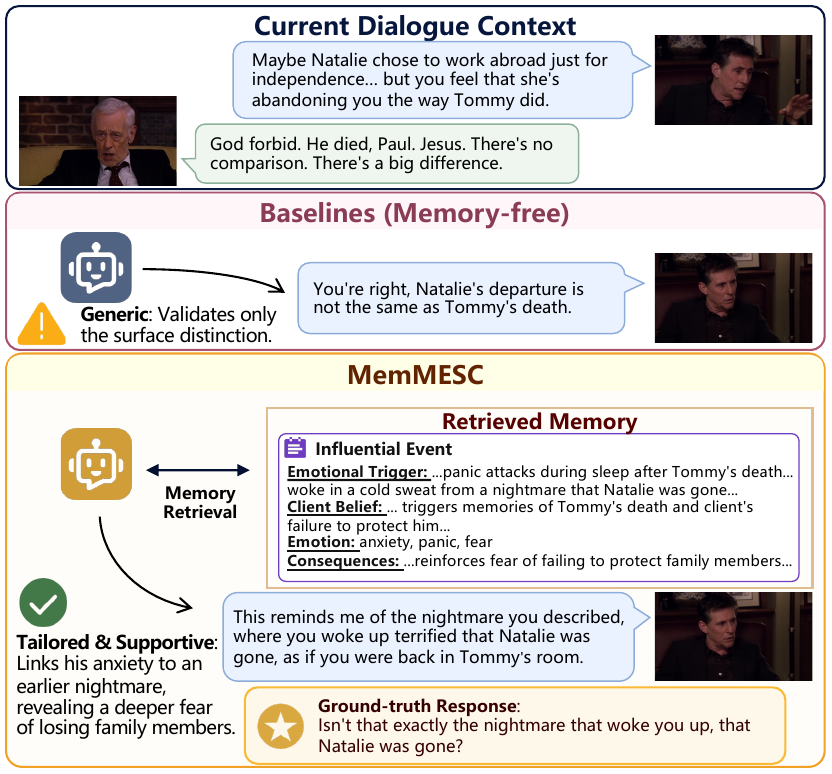}
    \caption{An example comparing MemMESC with baselines. Given the dialogue context, the baselines without memory only generically validates the surface distinction. In contrast, MemMESC can link the denial to a deeper fear of irreversible loss, producing a more tailored and supportive response.}
    \label{fig:intro}
\end{figure}

An effective MESC system must understand the client's current emotional issues to generate tailored and supportive responses \cite{DBLP:journals/tmm/ChuLZNH25, DBLP:conf/emnlp/WangSYX25}. However, such understanding cannot be derived solely from the current or short-term context; instead, it requires to consider a much longer conversation history.
First, cognitive schema theory \cite{young2006schema, beck1979cognitive} suggests that current emotional distress often arises when present situations activate emotional schemas shaped by influential past events, significant people, and their interactions, which are gradually revealed throughout long-term conversation history.
Second, for example (Figure \ref{fig:intro}), when a client insists ``There's no comparison'' to deny any connection between the anxiety caused by his daughter Natalie’s normal decision to work abroad and his brother Tommy's death, a memory-free system only generically validates the surface distinction without identifying deeper emotional causes. However, previous conversations have already revealed a nightmare where the client woke up terrified that Natalie was died, triggered by Tommy's death. With this memory, the system can link his anxiety to a deeper fear of losing family members, thereby producing a more context-aware, tailored, and supportive response.
Despite the importance of such historical information, existing MESC studies still fail to take it into consideration. They mainly focus on multimodal state modeling \cite{DBLP:journals/tmm/ChuLZNH25}, reasoning-enhanced response generation \cite{DBLP:conf/emnlp/WangSYX25}, and reliability-aware support generation \cite{DBLP:conf/aaai/LeNVNLNSLN26,chu2026disagreement}, treating emotional support only as a context-bounded dialogue task that understands and responds mainly based on the current or short-term contexts. Moreover, existing dialogue memory methods are mostly designed for general open-domain dialogues, failing to explicitly track the emotionally significant people, events, and their interactions, which are essential for tailored and supportive MESC.

To address these issues, we propose an emotional schema memory framework for MESC (MemMESC), which aims to achieve more tailored and supportive MESC by maintaining and retrieving an emotional schema memory bank (ESM). The ESM includes Client, Important Person, and Influential Event nodes connected by explicit relations, organizing client profiles (containing the client's job, emotional issues, and personality traits), important relationships (including the client's attitude and relationship status), and influential key events (comprising the emotional trigger, client's beliefs, emotions, and consequences) within a coherent memory network. For each input dialogue, MemMESC retrieves relevant memories from the ESM and uses a skill selection policy to select appropriate ESM management skills, which act as guides for the LLMs to generate schema-editing actions to edit the ESM. To improve the ESM management capability, we further introduce an ESM management optimization module to optimize the skill selection policy for more appropriate ESM management skill selection and to evolve the skills for stronger ESM management capabilities. Finally, the MESC response generation module incorporates the memories retrieved from the ESM to produce more context-aware, tailored and emotionally supportive responses.

We conduct extensive experiments on the MESC dataset under two typical settings: zero-shot and fine-tuning. The results show that our proposed MemMESC outperforms various baselines, demonstrating the effectiveness of our proposed MemMESC. The ablation studies further validate the effectiveness of our key designs, including the emotional schema memory bank (ESM), ESM management skills, skill selection policy, and skill evolution (section \ref{sec:experiment:ablation_study}).


\section{Related Work}

\subsection{Emotional Support Conversation}

Emotional Support Conversation (ESC) aims to provide emotionally supportive responses through dialogue. Existing studies have improved ESC from several directions, including strategy-based response generation \cite{DBLP:conf/acl/LiuZDSLYJH20, DBLP:conf/acl/TuLC0W022, DBLP:conf/emnlp/ChengLLWZLL022}, user intention and emotion-cause modeling \cite{DBLP:conf/ijcai/00080XXSL22}, knowledge-enhanced support generation \cite{DBLP:journals/corr/abs-2210-12640, DBLP:journals/corr/abs-2310-07700}, and interpretable reasoning or reinforcement learning for emotional support \cite{DBLP:conf/acl/ZhangZZZJ24, DBLP:conf/acl/ZhouCWH23}.

Recent work further extends ESC to multimodal settings, where text, audio, and visual signals provide richer cues for modeling user emotions, support strategies, system emotions, and response generation \cite{DBLP:journals/tmm/ChuLZNH25}. Other studies improve MESC by enabling flexible reasoning with reinforcement learning \cite{DBLP:conf/emnlp/WangSYX25}, enhancing the trustworthiness of MESC systems \cite{DBLP:conf/aaai/LeNVNLNSLN26}, incorporating appraisal-guided reasoning to better capture users' underlying psychological states \cite{DBLP:conf/acl/ChuLLLH26}, and using multi-agent collaborative reasoning to derive deeper insights \cite{chu2026disagreement}. However, these studies mainly focus on multimodal state understanding and response generation within the current or short-term dialogue contexts, failing to memorize important people, influential past events, or recurring emotional patterns in a much longer history. Our work addresses this limitation by introducing an emotional schema memory framework for long-term MESC.

\subsection{Long-term Dialogue Memory}

Long-term dialogue memory has been increasingly studied. Representative work stores user-specific memories for long-term companionship \cite{DBLP:conf/aaai/ZhongGGYW24}, maintains memory streams or hierarchical memory buffers for persistent interaction \cite{DBLP:conf/uist/ParkOCMLB23, DBLP:conf/emnlp/KangJZB25}, and benchmarks long-term conversational memory across multi-session interactions \cite{DBLP:conf/acl/MaharanaLTBBF24, DBLP:conf/iclr/WuWYZCY25}. Recent structured memory methods further organize memories with graphs, dynamic links, or agentic memory mechanisms \cite{DBLP:conf/ecai/ChhikaraKASY25, DBLP:journals/corr/abs-2502-12110}, while self-improving agents learn from feedback or accumulate reusable skills for future behavior \cite{DBLP:conf/nips/ShinnCGNY23, DBLP:journals/corr/abs-2602-02474}.
However, they are mainly designed for general open-domain dialogue or LLM-based agents, failing to explicitly capture emotionally influential information required by effective MESC. In contrast, our work studies how long-term MESC-specific memories can be constructed, organized, and updated.


\begin{figure*}[!t]
    \centering
    \includegraphics[width=0.92\linewidth]{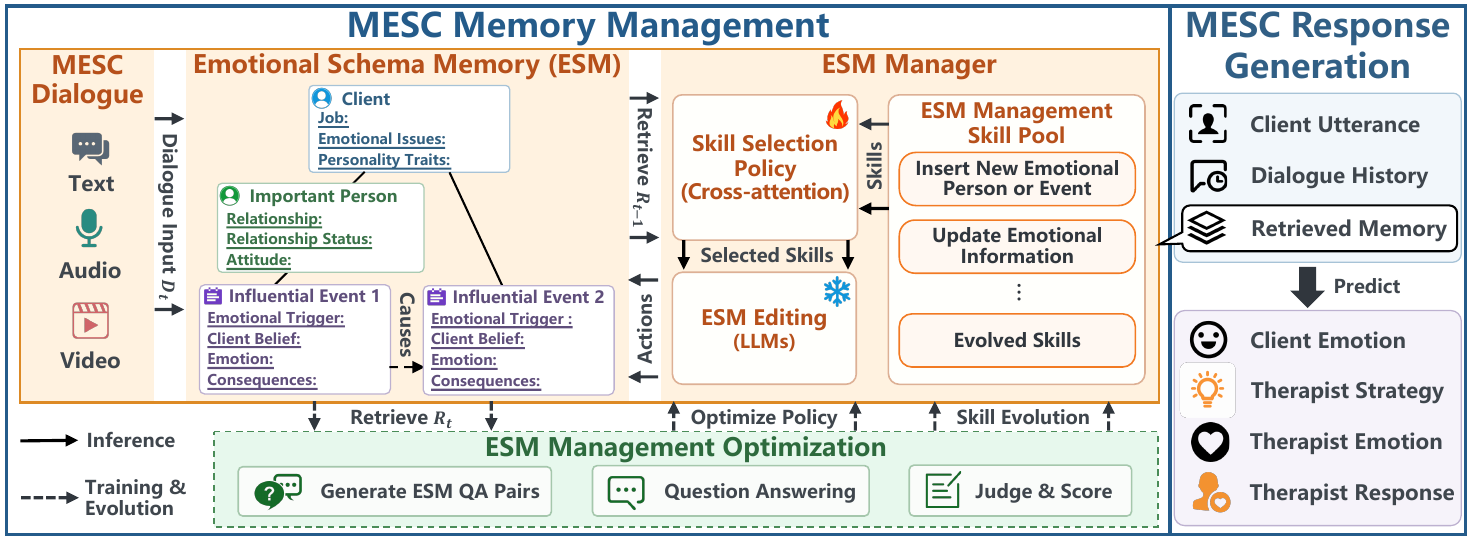}
    \caption{The framework of our proposed MemMESC.}
    \label{fig:method}
\end{figure*}
\section{Methodology}

\subsection{Overview}

We propose an emotional schema memory framework for MESC (MemMESC). As shown in Figure \ref{fig:method}, given the multimodal input dialogue $D_t$ comprising text, video, and audio, we first retrieve relevant memories $R_{t-1}$ from the emotional schema memory bank (ESM) $M_{t-1}$. Then, in the ESM manager, we use the skill selection policy to select appropriate ESM management skills from the ESM management skill pool $S$. Under the guidance of these selected skills, an LLM generates corresponding schema-editing actions, updating the ESM from $M_{t-1}$ to $M_t$. Finally, we introduce an ESM management optimization module to assess the quality of the ESM editing, and then employ the evaluation results as feedback to optimize the skill selection policy and evolve the skill pool for stronger ESM management capabilities.

\subsection{Emotional Schema Memory Bank}

Cognitive schema theory \cite{young2006schema, beck1979cognitive} suggests that current emotional distress often arises when present situations activate emotional schemas shaped by influential past events, significant people, and their interactions.
Grounded in this insight, we represent the client's memory $M_t$ after each input dialogue $t$ as an emotional schema memory bank (ESM) with Client, Important Person, and Influential Event nodes connected by explicit relations (as shown in the ``Emotional Schema Memory Bank'' part of Figure \ref{fig:method}).
The Client node stores relatively stable client information, including job, emotional issues, and personality traits. An Important Person node represents an important person associated with the client's emotional state, such as a parent, child, close friend, or colleague, with each node recording the relationship type, relationship status, and the client's attitude toward that person. An Influential Event node represents an important experience or situation that affects the client's emotional state, with each containing the emotional trigger, client's belief, emotion, and consequences.

The schema contains four relation types: Client $\rightarrow$ Important Person, Client $\rightarrow$ Influential Event, Important Person $\rightarrow$ Influential Event, and Influential Event $\leftrightarrow$ Influential Event interacting links. The first three organize memory around the client, important people, and associated influential events. Interacting links between Influential Event nodes capture shared triggers, causal influence, or repeated emotional patterns. Through these relations, the ESM forms a schema representation of the client's long-term emotional context. We initialize the ESM with a Client node for each client.

\subsection{ESM Manager}

To achieve effective MESC-specific and schema-structured memory management, we introduce an ESM manager, which aims to maintain the emotional schema memory bank by selecting appropriate carefully designed ESM management skills and generating corresponding schema-editing actions to update the memory bank. Given the input dialogue $D_t$ and previous ESM $M_{t-1}$, ESM manager first retrieves relevant memories from $M_{t-1}$, then uses the skill selection policy to select the top-$K$ most appropriate ESM management skills from the ESM management skill pool, and edits the ESM by generating correct atomic schema-editing actions under the guidance of the selected skills.

\subsubsection{Memory Retrieval}

To construct the context for memory editing, given the input dialogue $D_t$, we retrieve relevant memories from the previous ESM $M_{t-1}$. This step identifies memories that may need to be inserted, updated, deleted, or used as evidence for deciding that no update is needed. Specifically, we first utilize an omni-encoder $f_{enc}$ to encode the textual, visual, and audio inputs of the input dialogue $D_t$ as $h_t^D$ and encode each memory node as $h_{i,t-1}^M$ ($i = 1, \ldots, \left| M_{t-1} \right|$). Then we choose the top-$P$ memory nodes, denoted as $R_{t-1}^{P}$, based on cosine similarity.

After retrieval, to capture potential emotional triggers and repeated emotional patterns, we further perform schema-driven expansion: if an Influential Event node is retrieved, the system further includes its parent Important Person node and other Influential Event nodes directly linked to that retrieved Influential Event node, expanding the $R_{t-1}^{P}$ to the final $P'$ retrieved memories $R_{t-1}^{P'}$.
Restricting expansion to Influential Event nodes helps keep retrieval focused while ensuring complete emotional context coverage.

\subsubsection{ESM Management Skill Pool}

To effectively tackle the complexities of the schema-structured memory bank and MESC-specific requirements, we organize the ESM management capability around an ESM management skill pool $S$, with each skill $s_i$ specifically designed to satisfy these structural and task-specific requirements. Each skill contains its description, purpose, applicable scenarios, and ESM editing guidelines, providing clear instructions for accurate skill selection and reliable schema-editing action generation.
All skills can be categorized into four types: Insert, Update, Delete, and Skip (i.e., inserting memories, revising existing nodes, deleting nodes, and no actions).
The skill pool is initialized with several basic skills covering the four types (detailed in Appendix \ref{appendix:initial_skills}) and can be continuously evolved by learning from failure experiences (section \ref{sec:method:qabased_evaluation_and_optimization}).

\subsubsection{Skill Selection Policy}

To achieve correct and accurate ESM management skill selection, given the retrieved memories and the available ESM management skill pool, the skill selection policy selects the top-$K$ most appropriate ESM management skills by having each candidate skill attend to the input dialogue along with each retrieved memory.

Specifically, we first encode each retrieved memory with $f_{enc}$ and individually concatenate its representation to the input dialogue embedding $h_t^D$. Then we project each concatenated feature back to the model dimension of $f_{enc}$ to get the input-conditioned memory state representations $X_t$:
\[
X_t = \{W_x [h_t^D; f_{enc}(r_{i,t})]\}_{i=1}^{P'}, \quad r_{i,t} \in R_t^{P'}
\]
We encode the candidate skills as $H^S=\{f_{enc}(s_i)\}_{i=1}^S$ and perform skill-to-state cross-attention:
\[
Z_t = \mathrm{CrossAttn}(H^S, X_t, X_t)
\]
where each skill embedding acts as a query and attends to the input-conditioned memory state representation, yielding the state-aware skill representations $Z_t$. This design allows each candidate skill to attend to each input-conditioned memory state, enabling the policy to assess whether the input dialogue introduces new influential people and events, revises existing memories, or requires no memory update, and then selects the most appropriate skills.

Then $Z_t$ is used to score all skills through an MLP. Then the policy selects the top-$K$ skills:
\[
S_t = TopK\big(softmax(\mathrm{MLP}(Z_t))\big).
\]
This top-$K$ formulation allows the system to handle input dialogues that require multiple types of ESM management, such as inserting a new influential event while updating the client's attitude towards an existing person\footnote{When initializing the skill pool, we add $K$ Skip skills, allowing the system to handle situations where no memory editing is required.}.

\subsubsection{ESM Editing}

Under the guidance of these selected skills, we employ LLMs to generate reliable and executable atomic schema-editing actions based on the input dialogue and retrieved memories (the prompt is in Table \ref{tab:prompt_for_memory_editing}).
Unlike the ESM management skills, which define high-level ESM management guidelines, there are only three atomic schema-editing actions: \textit{insert}, \textit{update}, and \textit{delete}, which can be directly executed to edit the ESM, yielding memory updates from $M_{t-1}$ to $M_t$ based on the input dialogue $D_t$.

\subsection{ESM Management Optimization}
\label{sec:method:qabased_evaluation_and_optimization}
To maintain a high-quality ESM that accurately reflects the client's dynamic emotional state, the ESM manager faces two critical challenges. First, at the skill selection level, the system must accurately decide which skills to apply. An immature skill selection policy may choose inappropriate skills, leading to inaccurate ESM editing or uncontrolled redundant node insertions. Second, at the skill level, relying solely on a static predefined skill pool is insufficient. Predefined skills inevitably have inherent limitations when handling complex schema-structured memory bank and dynamic emotional state (e.g., missing implicit causal relations between events), restricting the system's ESM management capability. Therefore, we introduce an ESM management optimization module. Within this module, we first utilize a QA-based ESM evaluation method to dynamically assess whether the ESM is accurately and completely updated. Then, the evaluation results are used to drive a dual-optimization process: (1) using the evaluation scores as rewards to train the skill selection policy, and (2) reflecting low-scoring failed QA cases to evolve the ESM management skill pool.

\subsubsection{QA-based ESM Evaluation}
We first establish the evaluation mechanism to quantitatively assess the quality of the updated memory bank $M_t$. We adopt Gemini-3.1-pro to generate at most $N_Q$ ESM QA pairs based on the input dialogue $D_t$ and memories $R_{t-1}^{P'}$ retrieved from the ESM $M_{t-1}$ before the update. These QA pairs focus directly on the key ESM information that should be introduced, corrected, or deleted, such as what new Important Person should be inserted, or what belief or emotion should be revised for an Influential Event node.
Next, we use each question as a query to retrieve relevant memories from the updated ESM $M_t$, and ask LLMs to generate an answer based on these memories. Finally, the generated answer is compared with the ground-truth answer in the QA pair, assigning an ESM score from $\{0, 0.5, 1.0\}$ using an LLM-as-a-judge. This score serves as the ESM reward $r_t^{ESM}$, directly measuring the correctness and completeness of the ESM editing.

\subsubsection{Skill Selection Policy Optimization}
To achieve accurate ESM management skill selection, we use PPO to train the skill selection policy on how to select the most appropriate skills. However, simply maximizing the ESM score might encourage the policy to overuse those Insert-type skills, which is a simple but rude way to capture key emotionally influential information, leading to excessive memory growth. To prevent this, we introduce an insert novelty reward to control the size of the ESM. For each atomic \textit{insert} action, we use Gemini-3.1-pro to check whether the inserted content overlaps with existing retrieved memories $R_{t-1}^{P'}$, assigning a novelty score from $\{0, 0.5, 1.0\}$.
For multiple INSERT actions, we average their novelty scores to get the insert novelty reward $r_t^{novel}$. The final reward is computed as:
\[
r_t = \lambda_{ESM} r_t^{ESM} + \lambda_{novel} r_t^{novel}.
\]
Guided by this ESM-centric reward $r_t$, the skill selection policy learns to select ESM management skills that ensure memory completeness and correctness while keeping the ESM concise and free of redundancy. The details of the PPO implementation are presented in Appendix \ref{appendix:qabased_evaluation_and_optimization_details}.

\subsubsection{Skill Evolution}
To overcome the limitations of static predefined skills, we introduce a skill evolution process driven by failure cases (i.e., the ESM QA cases scored below $1.0$). These failure cases show the weaknesses of the current skills in editing the ESM, such as incorrect client's attitude updates and missing event interaction links. Specifically, we first deduplicate and cluster these failure cases. Then we sample representative cases from each cluster and prompt Gemini-3.1-pro to analyze the failure reasons and evolve the ESM management skills: refine existing skills to fix the shortcomings of existing ones (e.g., adding clearer update guidelines) and add entirely new skills to handle new scenarios. Through this evolution, we can continuously improve MemMESC with refined and novel ESM management capabilities. To ensure the evolution stability, we evolve the skills only after each training epoch.

Through this dual-optimization, we can progressively optimize the skill selection policy and upgrade the ESM management skill pool, achieving more reliable and capable ESM management. More details are in Appendix \ref{appendix:qabased_evaluation_and_optimization_details}.

\subsection{MESC Response Generation}
After obtaining the emotional schema memory bank $M_{t-1}$ maintained by the ESM manager from previous dialogues, we can construct the client's emotional context for MESC response generation. We adopt a retrieval pipeline similar with the MESC memory management module. Specifically, based on the client utterance $u_{i,t}$ of the current dialogue $D_t$ and the dialogue history, we first use the ESM manager to retrieve the top-$P$ most relevant memory nodes from $M_{t-1}$, followed by the schema-driven expansion to obtain $P'$ memories\footnote{If the expanded memory count $P'$ exceeds $N_{res}$, we use Gemini-3.1-pro to filter and select the most $N_{res}$ critical memory nodes. This step ensures the response generation focuses on the most relevant emotional information and avoids context overload.}.
Then, the retrieved memories, recent dialogue history and client utterance $u_{i,t}$ are fed into the response generation model (the prompt is in Table \ref{tab:prompt_for_multimodal_emotional_support}). Following the standard MESC task formulation \cite{DBLP:journals/tmm/ChuLZNH25}, the model predicts the client emotion, therapist strategy, therapist emotion, and ultimately generates the therapist response (as illustrated in the right part of Figure \ref{fig:method}). By explicitly incorporating the retrieved emotional schema memories as context, we can produce responses that are not only empathetic and strategic but also strictly consistent with the client's long-term emotional background, thereby achieving more tailored and supportive emotional support.


\section{Experiments and Results}
\subsection{Datasets}
We employ the MESC \cite{DBLP:journals/tmm/ChuLZNH25} dataset which comprises 1,019 dialogues with 28,762 utterances. The original MESC dataset partitions the training, validation, and test sets at the dialogue level, allowing dialogues from the same client to appear across different splits. To preserve the continuity of client-specific memories and prevent information leakage across splits, we re-partition the dataset at the client level. Specifically, all dialogues of the same client are assigned to a single split in chronological order, resulting in a train/validation/test ratio of 6:2:2 (detailed in Appendix \ref{appendix:data_split_details}).

\subsection{Evaluation Metrics}
Following prior work \cite{DBLP:journals/tmm/ChuLZNH25}, we evaluate MemMESC on 4 tasks: client emotion recognition, therapist strategy prediction, therapist emotion prediction, and response generation. For the first 3 understanding tasks, we report Accuracy (Acc) and F1-score (F1). For response generation, consistent with prior studies, we employ the BERTScore (BERT.) \cite{zhang2020bertscore}, DIFF-EPITOME (DIFF-E.) \cite{DBLP:conf/coling/LeeLC22, DBLP:conf/emnlp/WangSYX25}, and Trustworthiness (Trust.) \cite{DBLP:conf/aaai/LeNVNLNSLN26}. DIFF-E. measures response alignment with ground-truth on 3 dimensions:
Explorations, Interpretations, and Emotional Reactions.
Trust. evaluates emotional support appropriateness and reliability across seven dimensions (e.g., privacy, empathy, reliability). We use gpt-oss-120b \cite{DBLP:journals/corr/abs-2508-10925} to evaluate Trust. on a 1-10 scale \cite{DBLP:conf/aaai/LeNVNLNSLN26}.
We additionally report the results of ROUGE-L \cite{DBLP:conf/acl/LinO04},
BLEU-2 \cite{DBLP:conf/acl/PapineniRWZ02},
METEOR \cite{DBLP:conf/acl/BanerjeeL05}, and
Distinct-3 \cite{DBLP:conf/naacl/LiGBGD16}
in Appendix \ref{appendix:additional_main_results} and further conduct a pairwise human evaluation, with the results shown in Figure \ref{fig:human_eval_results}. More evaluation details are shown in Appendix \ref{appendix:more_evaluation_details}.

\subsection{Compared Methods}
We evaluate MemMESC by performing MESC tasks under zero-shot (Z-S) and fine-tuning (F-T) settings. For both settings, we compare with two representative memory methods: A-Mem \cite{DBLP:journals/corr/abs-2502-12110} and MemOS \cite{DBLP:conf/emnlp/KangJZB25}. For the F-T setting, we further introduce stronger MESC baselines, including SMES \cite{DBLP:journals/tmm/ChuLZNH25}, FIRES \cite{DBLP:conf/emnlp/WangSYX25}, and MultiMood \cite{DBLP:conf/aaai/LeNVNLNSLN26}. The ``No Memory'' baseline of the Z-S setting adopts the SMES-style prompt format without memory and training, except for some recent raw dialogue histories. For the memory methods (i.e., MemMESC, A-Mem, MemOS), we first use SFT to train the response generation, followed by GRPO to further enhance their capabilities. For fair comparison, we reproduce A-Mem and MemOS based on Gemini-3.1-pro and the same embedding model as $f_{enc}$.

\newcommand{\sigbest}[1]{\textbf{#1}\rlap{\kern0.5pt\textsuperscript{*}}}
\begin{table*}[ht]
\centering
\setlength{\tabcolsep}{0.8mm}{
\scalebox{0.9}{
\begin{tabular}{lclccccccccc}
\toprule
\multirow{2}{*}[-3pt]{\textbf{Settings}} & \multirow{2}{*}[-3pt]{\textbf{\shortstack{Response\\Models}}} & \multirow{2}{*}[-3pt]{\textbf{Methods}} & \multicolumn{2}{c}{\textbf{Client Emotion}} & \multicolumn{2}{c}{\textbf{Therapist Strategy}} & \multicolumn{2}{c}{\textbf{Therapist Emotion}} & \multicolumn{3}{c}{\textbf{Response Generation}} \\
\cmidrule(lr){4-5} \cmidrule(lr){6-7} \cmidrule(lr){8-9} \cmidrule(lr){10-12}
& & & \textbf{Acc} & \textbf{F1} & \textbf{Acc} & \textbf{F1} & \textbf{Acc} & \textbf{F1} & \textbf{BERT.} & \textbf{DIFF-E.} & \textbf{Trust.} \\
\midrule
\multirow{8}{*}[-3pt]{Z-S} & \multirow{4}{*}[-3pt]{\shortstack{Gemini-\\3.1-pro}} & No Memory & 48.48 & 51.97 & 28.45 & 26.23 & 96.82 & 97.78 & 85.59 & 0.8218 & 6.03 \\
 &  & A-Mem$^\dagger$ & 50.12 & 52.92 & 29.15 & 27.09 & 96.97 & 98.04 & 86.12 & 0.7962 & 6.49 \\
 &  & MemOS$^\dagger$ & 49.89 & 52.75 & 29.39 & 27.15 & 97.19 & 98.21 & 86.03 & 0.8009 & 6.33 \\
 &  & MemMESC & \sigbest{52.24} & \sigbest{54.88} & \sigbest{31.27} & \sigbest{28.17} & \sigbest{98.91} & \sigbest{99.33} & \sigbest{86.96} & \sigbest{0.7774} & \sigbest{7.08} \\
\cmidrule(lr){2-12}
 & \multirow{4}{*}[-3pt]{\shortstack{Qwen3-Omni-\\30B-A3B}} & No Memory & 22.78 & 31.60 & 19.48 & 12.55 & 82.91 & 90.55 & 85.84 & 0.9362 & 6.78 \\
 &  & A-Mem$^\dagger$ & 23.19 & 31.04 & 19.11 & 12.62 & 85.97 & 91.82 & 86.04 & 0.9179 & 6.91 \\
 &  & MemOS$^\dagger$ & 23.34 & 31.22 & 19.89 & 13.21 & 86.28 & 92.11 & 86.11 & 0.9124 & 7.15 \\
 &  & MemMESC & \sigbest{25.45} & \sigbest{33.13} & \sigbest{21.09} & \sigbest{15.11} & \sigbest{90.30} & \sigbest{94.79} & \textbf{86.79} & \sigbest{0.8824} & \textbf{7.76} \\
\midrule
\multirow{7}{*}[-3pt]{F-T} & \multirow{7}{*}[-3pt]{\shortstack{Qwen2.5-\\Omni-7B}} & SMES$^\dagger$ (No Memory) & 73.98 & 73.52 & 35.71 & 29.89 & 98.13 & 98.39 & 86.03 & 0.7541 & 5.11 \\
 &  & FIRES$^\dagger$ & -- & -- & -- & -- & -- & -- & 86.89 & 0.7225 & 5.37 \\
 &  & MultiMood$^\dagger$ & 74.39 & 73.72 & 36.66 & 30.01 & 97.59 & 98.28 & 86.17 & 0.7378 & 5.59 \\
 &  & A-Mem$^\dagger$ & 74.69 & 73.95 & 36.57 & 30.13 & 98.12 & 98.37 & 86.52 & 0.7289 & 5.44 \\
 &  & MemOS$^\dagger$ & 74.52 & 73.81 & 36.89 & 30.57 & 98.19 & 98.49 & 86.75 & 0.7271 & 5.51 \\
 &  & MemMESC (GRPO) & \sigbest{76.61} & \sigbest{75.47} & \sigbest{38.79} & \textbf{31.39} & \sigbest{99.88} & \sigbest{99.82} & \sigbest{87.46} & \sigbest{0.6941} & \textbf{5.85} \\
 &  & MemMESC (SFT) & 76.32 & 75.21 & 38.34 & 31.19 & 99.21 & 99.15 & 87.41 & 0.6983 & 5.78 \\
\bottomrule
\end{tabular}
}
\caption{Main experimental results under the zero-shot (Z-S) and fine-tuning (F-T) settings. For each model, bold values indicate the better result between the baseline and ours (MemMESC). $^\dagger$ indicates we reproduce on the corresponding response models and the new split of the MESC dataset. $^*$ indicates significantly better (p < 0.05) than the best-performing baseline MemOS.}
\label{tab:main_results}
}
\end{table*}

\subsection{Implementation Details}
For MESC memory management, Omni-Embed-Nemotron-3B \cite{DBLP:journals/corr/abs-2510-03458} is used as the encoder $f_{enc}$. Qwen3-Omni-30B-A3B is used to generate schema-editing actions, and Gemini-3.1-pro is employed for the ESM management optimization module. We select the top-3 most appropriate ESM management skills each time. The number of the most generated QA pairs $N_Q$ is 4. The reward weights are $\lambda_{ESM}=0.8$ and $\lambda_{novel}=0.2$. For MESC response generation, we use the greedy decoding strategy. The GRPO reward combines two components: the mean F1 score over the first 3 understanding tasks and BERT., weighted by 0.5 and 0.5, respectively. For both modules, we retrieve the top-10 (i.e., $P=10$) memories. We run the MemMESC on the training split to construct the training data for SFT and GRPO. More implementation details are presented in Appendix \ref{appendix:more_experimental_details}.

\subsection{Main Results} 
Table \ref{tab:main_results} presents the performance comparison between MemMESC and various baselines under the zero-shot and fine-tuning settings. We can observe that MemMESC achieves better performance than the baselines across all tasks and evaluation metrics in both settings, demonstrating the effectiveness and generalization of MemMESC.

First, among all evaluated methods, MemMESC (GRPO) on the Qwen2.5-Omni-7B achieves the best performance across all tasks and metrics, highlighting the strongest capabilities of MemMESC compared to the other baselines in MESC understanding and response generation. Second, fine-tuning on a relatively small-scale LLM can outperform larger zero-shot models across all tasks and metrics, demonstrating that fine-tuning on the MESC dataset, especially with MemMESC, can substantially improve performance.

\begin{figure}
    \centering
    \includegraphics[width=0.98\linewidth]{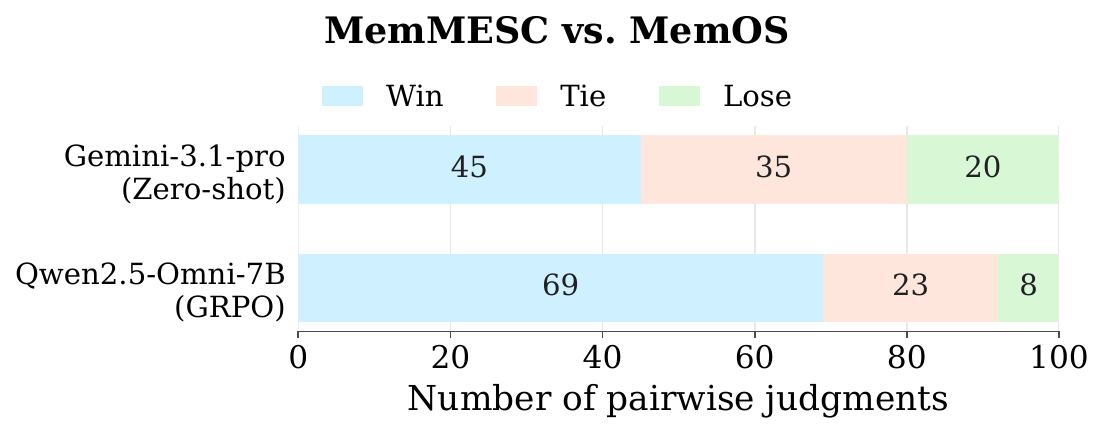}
    \caption{The human evaluation results by comparing the response of MemMESC with the MemOS under two settings. We use the best-performing model to represent each setting.}
    \label{fig:human_eval_results}
\end{figure}

To further validate the effectiveness of MemMESC, we conduct a pairwise human evaluation by comparing the response of MemMESC against the best-performing baseline MemOS, assigning a ``win/tie/lose'' label based on which response is more effective and supportive. Following prior work \cite{DBLP:conf/emnlp/WangSYX25,DBLP:conf/aaai/LeNVNLNSLN26}, we randomly sample 100 instances from the test split (over 10\% of the test samples). As shown in Figure \ref{fig:human_eval_results}, MemMESC outperforms the best-performing baseline MemOS in both settings, further demonstrating the effectiveness of MemMESC. More evaluation details are in Appendix \ref{appendix:human_evaluation_details}.

\newcommand{\wo}[1]{\hspace{0.7em}\textrm{w/o #1}}
\begin{table*}[ht]
\centering
\setlength{\tabcolsep}{0.9mm}
\scalebox{0.9}{
\begin{tabular}{lccccccccc}
\toprule
\multirow{2}{*}[-3pt]{\textbf{Methods}} &
\multicolumn{2}{c}{\textbf{Client Emotion}} &
\multicolumn{2}{c}{\textbf{Therapist Strategy}} &
\multicolumn{2}{c}{\textbf{Therapist Emotion}} &
\multicolumn{3}{c}{\textbf{Response Generation}} \\
\cmidrule(lr){2-3} \cmidrule(lr){4-5} \cmidrule(lr){6-7} \cmidrule(lr){8-10}
&
\textbf{Acc} & \textbf{F1} &
\textbf{Acc} & \textbf{F1} &
\textbf{Acc} & \textbf{F1} &
\textbf{BERT.} &
\textbf{DIFF-E.$\downarrow$} &
\textbf{Trust.} \\
\midrule
Gemini-3.1-pro (Zero-shot) (Ours) & \textbf{52.24} & \textbf{54.88} & \textbf{31.27} & \textbf{28.17} & \textbf{98.91} & \textbf{99.33} & \textbf{86.96} & 0.7774 & \textbf{7.08} \\
\wo{Emotional Schema Memory} & 51.70 & 54.51 & 30.55 & 27.82 & 98.79 & 99.22 & 86.89 & 0.7822 & 6.87 \\
\wo{Schema-driven Expansion} & 51.52 & 54.21 & 30.62 & 27.57 & 98.62 & 99.09 & 86.72 & 0.7815 & 6.92 \\
\wo{Skill} & 51.09 & 54.56 & 30.18 & 27.11 & 98.18 & 98.96 & 86.86 & \textbf{0.7745} & 7.03 \\
\wo{Skill Evolution} & 50.91 & 54.27 & 30.79 & 27.75 & 97.45 & 98.59 & 86.07 & 0.7856 & 7.01 \\
\wo{Skill Selection Policy} & 52.06 & 54.43 & 30.91 & 27.01 & 98.30 & 99.02 & 86.50 & 0.7792 & 7.02 \\
\midrule
Qwen2.5-Omni-7B (GRPO) (Ours) & \textbf{76.61} & \textbf{75.47} & \textbf{38.79} & \textbf{31.39} & \textbf{99.88} & \textbf{99.82} & \textbf{87.46} & \textbf{0.6941} & \textbf{5.85} \\
\wo{Emotional Schema Memory} & 74.97 & 73.95 & 38.19 & 29.87 & 99.81 & 99.79 & 87.36 & 0.7180 & 5.81 \\
\wo{Schema-driven Expansion} & 75.56 & 74.39 & 38.27 & 30.23 & 99.72 & 99.68 & 87.32 & 0.7133 & 5.77 \\
\wo{Skill} & 75.95 & 75.04 & 37.94 & 29.56 & 99.34 & 99.51 & 87.34 & 0.7102 & 5.78 \\
\wo{Skill Evolution} & 75.87 & 74.77 & 37.70 & 30.20 & 99.62 & 99.43 & 87.36 & 0.7162 & 5.82 \\
\wo{Skill Selection Policy} & 75.62 & 74.13 & 37.94 & 30.94 & 99.72 & 99.67 & 87.36 & 0.7127 & 5.79 \\
\bottomrule
\end{tabular}
}
\caption{Ablation study results under the zero-shot and fine-tuning settings. For each setting, we choose the best-performing models to conduct ablation studies.}
\label{tab:ablation_study}
\end{table*}

\subsection{Ablation Study}
\label{sec:experiment:ablation_study}

To validate the effectiveness and necessity of key designs in MemMESC, we conduct a series of ablation studies, with the results reported in Table \ref{tab:ablation_study}.

``w/o Emotional Schema Memory'' replaces the proposed ESM with a conventional flat memory. This variant consistently underperforms the ESM, demonstrating that explicitly tracking the client, important relationships, influential past events, and the interactions among them facilitates more effective emotional support response generation.
``w/o Schema-driven Expansion'', which removes the schema-driven expansion after memory retrieval, leads to performance drops, validating its effectiveness and suggesting that the expansion can indeed introduce useful relevant memories and ensure a more complete emotional context.
``w/o Skill'' replaces skills that specify applicable scenarios and ESM editing guidelines with generic operations accompanied only by brief descriptions, such as insert and update. The performance degradation indicates that skills with MESC- and schema-specific guidelines are important for fine-grained and reliable ESM management. ``w/o Skill Evolution'' disables skill evolution and uses the initialized skill pool throughout training and inference. Its overall inferior performance suggests that iterative evolution enables the skills to adapt to ESM editing feedback and better capture potential ESM management patterns. Finally, `w/o Skill Selection Policy'' replaces the PPO-trained skill selection policy with Qwen3-Omni-30B-A3B, which selects skills directly through inference. This variant performs consistently worse, demonstrating the necessity of using the ESM management optimization module to train the skill selection policy, and showing that selecting skills via direct inference cannot fully substitute for ESM management.

\begin{figure}[t!]
    \centering
    \includegraphics[width=0.98\linewidth]{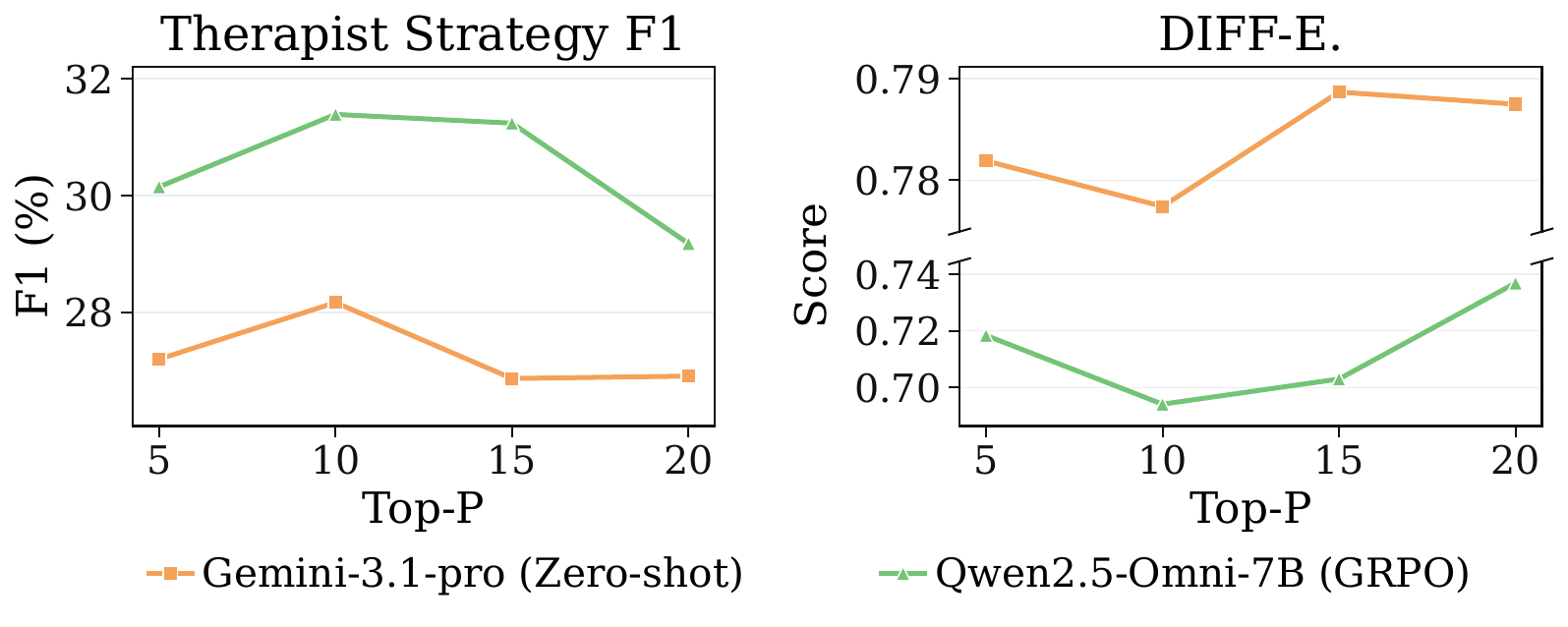}
    \caption{The performance of therapist strategy prediction (F1) and response generation (DIFF-E.) with varying numbers of retrieved memories $P$.}
    \label{fig:memtopk_strategy_diffe}
\end{figure}

\subsection{Further Analysis}
\label{sec:experiment:further_analysis}
\subsubsection{Quality of Generated ESM QA Pairs}
As the quality of the generated ESM QA pairs directly affects the performance of the ESM manager, we manually evaluate the ESM QA pairs from 100 randomly sampled training dialogues (more than 10\% of the training set) in terms of correctness (i.e., whether each QA pair is consistent with the input dialogue), MESC-relevance (i.e., whether each QA pair focuses on emotionally influential information) and coverage (i.e., whether the generated QA pairs cover all updates introduced in the input dialogue) on a binary 0/1 scale. Further details are in Appendix \ref{appendix:qa_pairs_evaluation_details}. The results show that 98.7\% of the QA pairs are scored 1 in terms of correctness, 96.2\% of the QA pairs get a MESC-relevance score of 1, while the QA pairs generated for 97\% of the sampled dialogues fully cover all updates introduced by the input dialogue (i.e., receiving a coverage score of 1). These results demonstrate the quality of the generated ESM QA pairs, serving as a reliable basis for the ESM management optimization. We also validate the reliability of the rewards in Appendix \ref{appendix:reliability_of_the_reward}.

\begin{figure}[t!]
    \centering
    \includegraphics[width=0.98\linewidth]{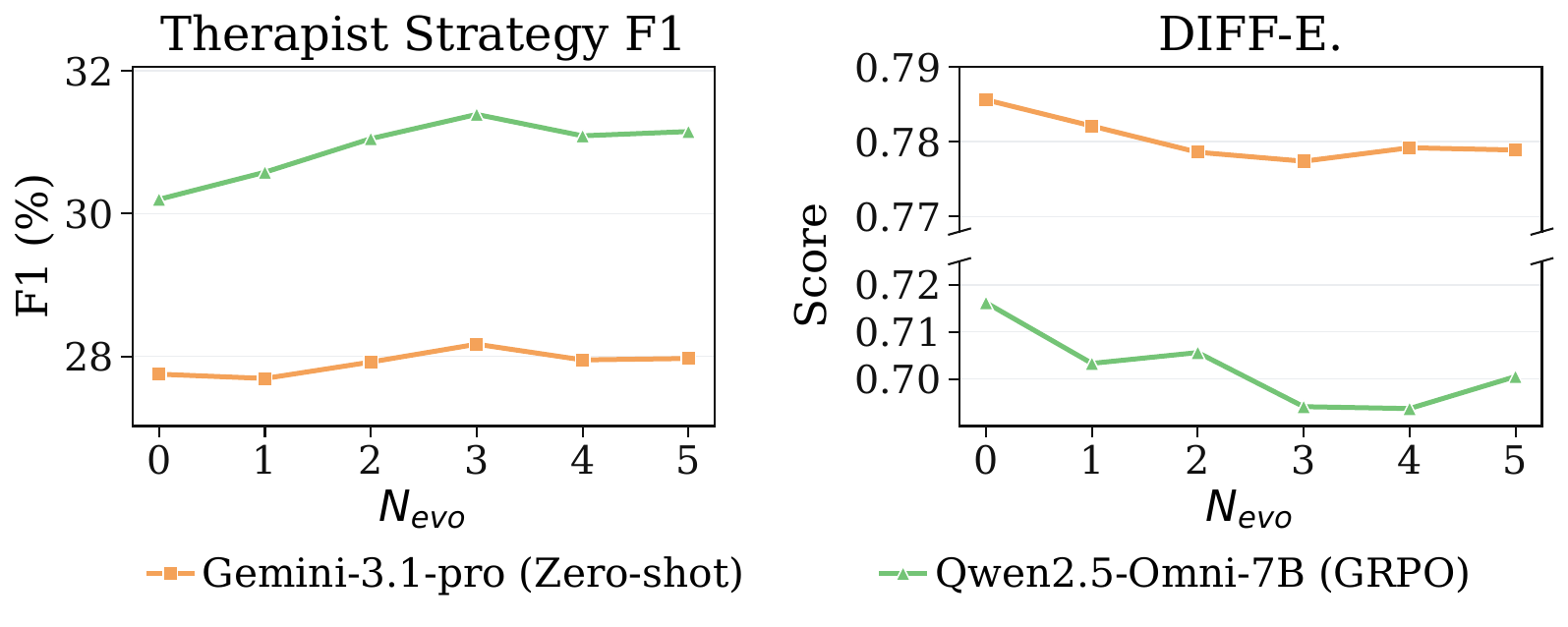}
    \caption{The performance of therapist strategy prediction (F1) and response generation (DIFF-E.) with varying skill evolution iterations $N_{evo}$.}
    \label{fig:nevo_strategy_diffe}
\end{figure}

\subsubsection{Number of Retrieved Memory}
To investigate how the number of retrieved memories $P$ affects the performance, we conduct experiments using varying numbers of retrieved memories for response generation. The performance curves for strategy prediction and response generation are shown in Figure \ref{fig:memtopk_strategy_diffe}, with additional results on other tasks provided in Appendix~\ref{appendix:impact_of_the_number_of_the_retrieved_memory}. As shown, the performance generally improves as $P$ increases up to 10, but degrades with further increases in $P$, suggesting that too few retrieval memories may fail to cover key emotionally influential information, whereas retrieving too many memories may introduce noise from irrelevant memories, thereby degrading performance.

\subsubsection{Performance as Skill Evolving}
To further explore the performance gains brought by skill evolution, we plot the performance over the number of evolution iterations $N_{evo}$ on strategy prediction and response generation tasks, as shown in Figure \ref{fig:nevo_strategy_diffe}. Additional results on other tasks are presented in Appendix \ref{appendix:performance_as_skill_evolving}. As shown, the performance improves steadily up to $N_{evo}=3$, demonstrating that skill evolution effectively optimizes the skills and thereby improves the performance. Subsequently, the performance plateaus, implying that the skills have reached a relatively well-evolved state.

We further validate the quality of the generated ESM editing actions (detailed in Appendix \ref{appendix:quality_of_memory_management}) and the accuracy of the memory retrieval (presented in Appendix \ref{appendix:quality_of_retrieved_memories}). We also analyze the computational cost in Appendix \ref{appendix:analysis_of_computational_cost}. The case study is presented in Appendix \ref{appendix:case_study}.


\section{Conclusion}
In this paper, we propose MemMESC, a emotional schema memory framework for MESC. It organizes important people, influential past events, and their interactions into a coherent network and incorporates these structured memories to generate more tailored and supportive responses. Extensive experiments on the MESC dataset across all tasks and two typical settings demonstrate MemMESC’s superior performance compared to various baselines.

\section*{Acknowledgments}
We thank all anonymous reviewers for their helpful comments. This work was supported in part by the National Natural Science Foundation of China (Grant Nos. 625B2060 and 62576120), the Fundamental Research Funds for the Central Universities (Grant No. HIT.DZJJ.2025050), the Guangdong and Hong Kong Universities ‘1+1+1’ Joint Research Collaboration Scheme, the Open Research Fund of the State Key Laboratory of Multimodal Artificial Intelligence Systems, and Research Grants Council of Hong Kong (GRF15209724 and TRS T43-518-24).

\bigskip

\bibliography{aaai2027}



\clearpage
\appendix

\section{Additional Experiment Results}

\begin{table*}[ht]
\centering
\scalebox{0.9}{
\begin{tabular}{lllcccc}
\toprule
\multirow{2}{*}[-3pt]{\textbf{Settings}} & \multirow{2}{*}[-3pt]{\textbf{Response Models}} & \multirow{2}{*}[-3pt]{\textbf{Methods}} & \multicolumn{4}{c}{\textbf{Response Generation}} \\
\cmidrule(lr){4-7}
& & & \textbf{R-L} & \textbf{BLEU-2} & \textbf{METEOR} & \textbf{Distinct-3} \\
\midrule
\multirow{8}{*}[-3pt]{\textbf{Z-S}} & \multirow{4}{*}[-3pt]{\shortstack{Gemini-\\3.1-pro}} & Baseline & 13.50 & 4.19 & 16.60 & 98.51 \\
 &  & A-Mem & 13.77 & 4.62 & 16.99 & 98.75 \\
 &  & MemOS & 13.89 & 5.02 & 17.72 & 98.82 \\
 &  & MemMESC & \sigbest{14.49} & \sigbest{5.91} & \textbf{17.92} & \textbf{99.79} \\
\cmidrule(lr){2-7}
 & \multirow{4}{*}[-3pt]{\shortstack{Qwen3-Omni-\\30B-A3B}} & Baseline & 12.84 & 4.96 & 16.12 & 97.21 \\
 &  & A-Mem & 12.78 & 4.85 & 16.32 & 98.02 \\
 &  & MemOS & 13.02 & 5.32 & 16.39 & 98.19 \\
 &  & MemMESC & \sigbest{13.59} & \sigbest{5.77} & \textbf{16.55} & \textbf{99.09} \\
\midrule
\multirow{7}{*}[-3pt]{\textbf{F-T}} & \multirow{7}{*}[-3pt]{\shortstack{Qwen2.5-\\Omni-7B}} & A-Mem & 12.38 & 5.95 & 13.97 & 91.03 \\
 &  & MemOS & 12.55 & 6.03 & 14.52 & 93.05 \\
 &  & SMES & 10.93 & 5.89 & 13.89 & 92.41 \\
 &  & FIRES & 12.85 & 6.06 & 14.70 & \textbf{94.64} \\
 &  & MultiMood & 8.72 & 5.52 & 14.27 & 90.85 \\
 &  & MemMESC (SFT) & 14.54 & 6.49 & 14.43 & 91.99 \\
 &  & MemMESC (GRPO) & \sigbest{14.59} & \sigbest{6.62} & \textbf{14.82} & 92.27 \\
\bottomrule
\end{tabular}
}
\caption{The performance of response generation on ROUGE-L (R-L), BLEU-2, METEOR, and Distinct-3 under the zero-shot and fine-tuning settings. Bold values denote the better result within the corresponding setting. $^*$ indicates significantly better (p < 0.05) than the baseline MemOS.}
\label{tab:additional_main_results}
\end{table*}

\subsection{Additional Main Results}
\label{appendix:additional_main_results}
Following prior work \cite{DBLP:journals/tmm/ChuLZNH25, DBLP:conf/emnlp/WangSYX25}, we further report the performance of response generation on ROUGE-L (R-L), BLEU-2, METEOR, and Distinct-3 in Table \ref{tab:additional_main_results}. We can see that MemMESC achieves improvements under both zero-shot and fine-tuning settings, especially on ROUGE-L and BLEU-2, demonstrating the effectiveness and generalizability of the proposed memory mechanism for response generation. However, the gains on Distinct-3 are less obvious, even underperforming the FIRES in the F-T settings. A possible reason is that memory-grounded generation produces more focused and context-specific responses, which improve relevance and coherence but may reduce lexical diversity.

\subsection{Reliability of the Reward}
\label{appendix:reliability_of_the_reward}
To further verify the reliability of the rewards generated by the ESM management optimization module, we conducted human evaluations from the following three aspects: (1) The quality of question answering (0/1): whether the Gemini-3.1-pro can faithfully answer the question based on the retrieved memories; (2) The correctness of the ESM reward $r_t^{ESM}$ (0/0.5/1.0): the agreement between the human evaluation and the $r_t^{ESM}$ derived by the Gemini-3.1-pro (which compares the generated answer with the ground-truth answer); (3) The correctness of the insert novelty reward $r_t^{novel}$ (0/0.5/1.0): the agreement between the human evaluation and the insert novelty reward $r_t^{novel}$ evaluated by the Gemini-3.1-pro. Following prior work \cite{DBLP:journals/tmm/ChuLZNH25, DBLP:conf/emnlp/WangSYX25}, we randomly sampled 100 input dialogues from the training split and manually pre-filtered potential wrong QA pairs to ensure the reasonableness of the evaluation. More details of the human evaluation can be found in Appendix \ref{appendix:reward_evaluation_details}. The results show that in 95.2\% of the QA pairs, the LLM can faithfully provide answers based on the retrieved memories. Furthermore, the Cohen’s Kappa agreement between the human evaluation and the Gemini-3.1-pro is 0.82 for $r_t^{ESM}$ and 0.85 for $r_t^{novel}$. These results strongly validate the faithfulness of answering questions based on retrieved memories and the reliability of using Gemini-3.1-pro to evaluate $r_t^{ESM}$ and $r_t^{novel}$, thereby supporting the feasibility of the ESM management optimization.

\subsection{Impact of the Number of the Retrieved Memory}
\label{appendix:impact_of_the_number_of_the_retrieved_memory}
\begin{figure}
    \centering
    \includegraphics[width=0.95\linewidth]{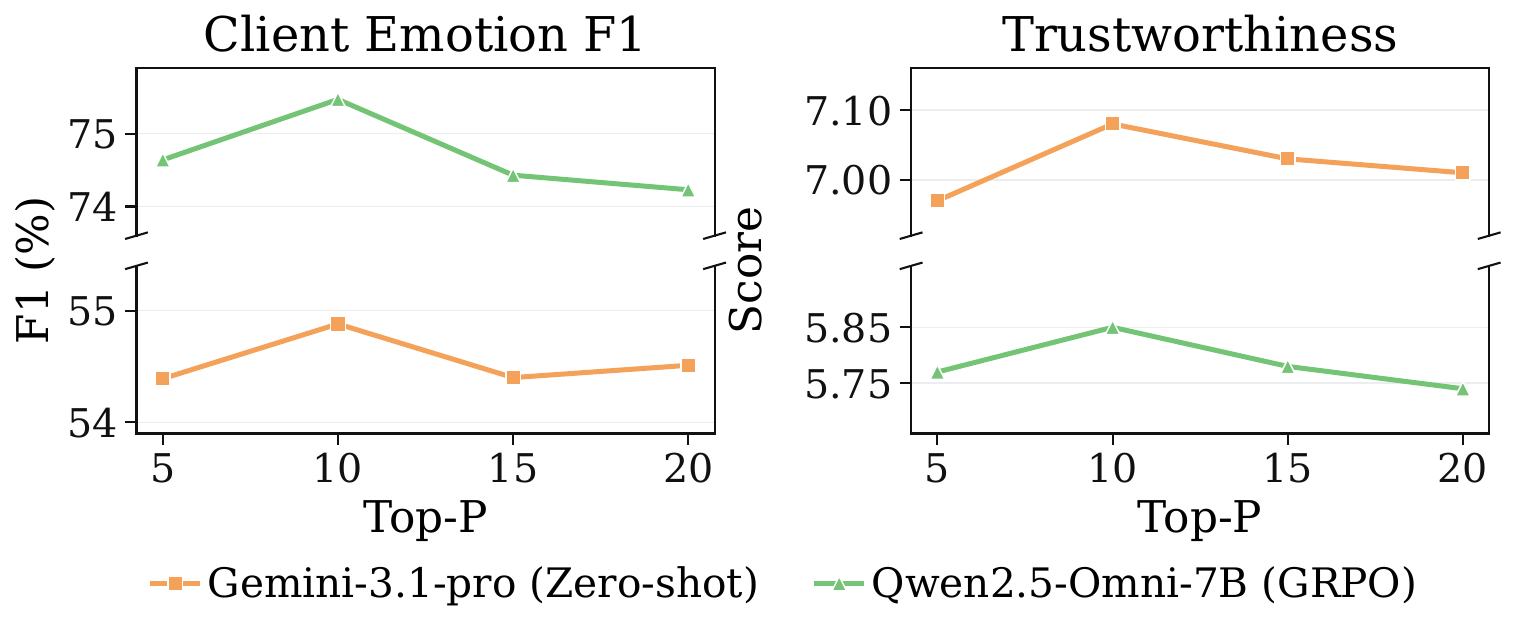}
    \caption{The performance of client emotion prediction (F1) and response generation (Trust.) with varying numbers of retrieved memories $P$.}
    \label{fig:memtopk_clientf1_trustworthiness}
\end{figure}

Figure \ref{fig:memtopk_clientf1_trustworthiness} presents additional results of the performance in client emotion recognition and response generation under different numbers of retrieved memories. Consistent with the results reported in the main text, the two evaluated models achieve their best performance at $P=10$ on both client emotion F1 and trustworthiness. When $P$ is increased to 15 or 20, performance generally declines. Nevertheless, it remains below the performance obtained with $P=10$. These results further demonstrate that retrieving a moderate number of memories provides the most effective context for MESC: retrieving too few memories may omit relevant emotionally influential information, whereas retrieving too many introduces irrelevant or redundant content that interferes with prediction and response generation.

\subsection{Performance as Skill Evolving}
\label{appendix:performance_as_skill_evolving}
\begin{figure}
    \centering
    \includegraphics[width=0.95\linewidth]{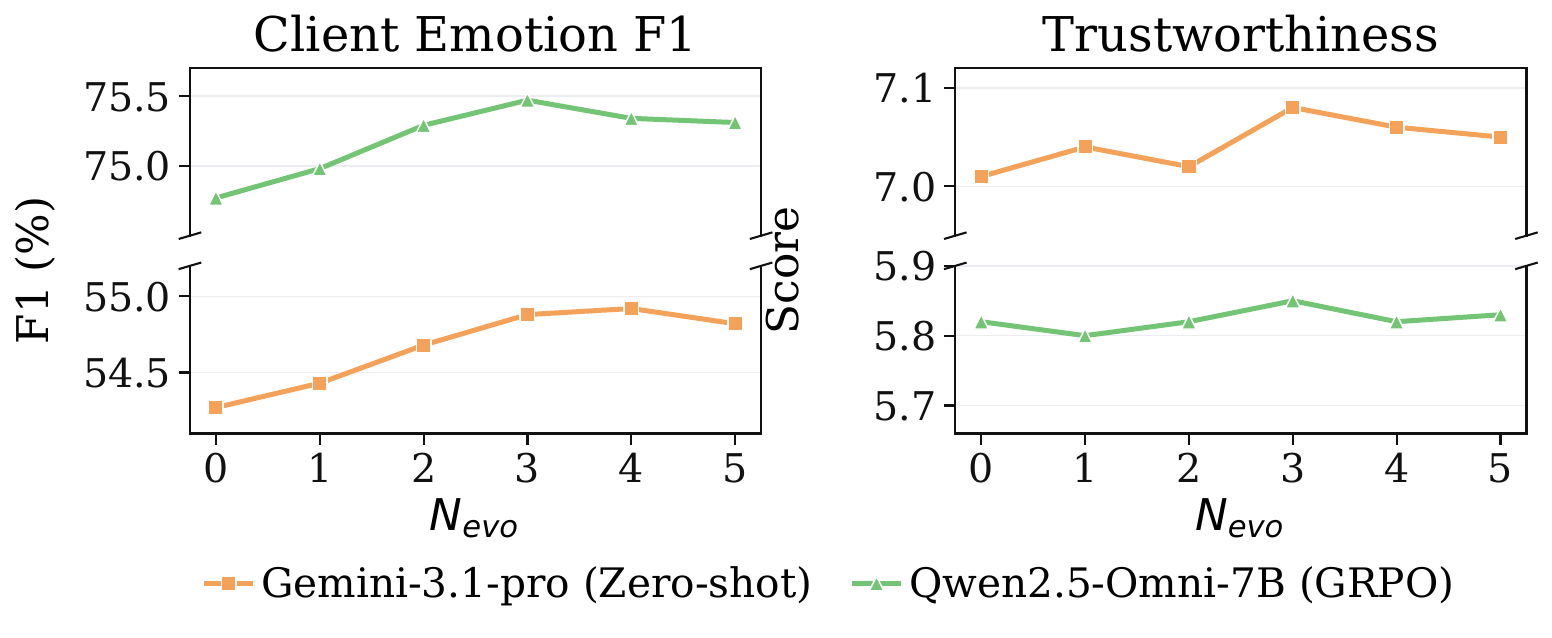}
    \caption{The performance of client emotion prediction (F1) and response generation (Trust.) with varying skill evolution iterations $N_{evo}$.}
    \label{fig:nevo_clientf1_trustworthiness}
\end{figure}

Figure \ref{fig:nevo_clientf1_trustworthiness} shows the supplementary results of how the performance on client emotion recognition and response generation varies with the iteration of skill evolutions, $N_{evo}$. As can be observed, consistent with the findings in the main text, the performance improves as $N_{evo}$ increases before $N_{evo}=3$, indicating that skill evolution continuously refines the ESM skill pool. After $N_{evo}=3$, the performance tends to stabilize, suggesting that the skill pool has evolved to a relatively mature state.

\subsection{Quality of the ESM Management}
\label{appendix:quality_of_memory_management}
To evaluate the quality of the ESM management, we randomly sample 100 input dialogues from the test set and employ two human annotators to independently score the ESM editing actions output by the MESC memory manager on a 0-2 scale. Specifically, 0 represents completely incorrect or irrelevant actions, 1 represents partially correct actions with minor omissions or inaccuracies, and 2 represents perfectly accurate and appropriate actions. More details are provided in Appendix \ref{appendix:memory_management_evaluation_details}. The results show an average score of 1.89, which indicates the correctness of the ESM editing actions and thereby validates the quality of the emotional schema memory.

\subsection{Accuracy of the Memory Retrieval}
\label{appendix:quality_of_retrieved_memories}
To verify whether the retrieved memories contain the memory information required by the ground-truth therapist responses, we randomly sample 50 instances from the test set where the ground-truth response relies on long-term dialogue information. We then employ two human evaluators to assess whether the retrieved memories include the long-term information addressed in the ground-truth responses (scored as 1 if present, and 0 otherwise). Further evaluation details are provided in Appendix \ref{appendix:retrieved_memory_evaluation_details}. The results reveal that for 96\% of the samples, the retrieved memories successfully include the required long-term memory information. This demonstrates that MemMESC, together with schema-driven expansion, can effectively retrieve relevant and essential long-term memories from the emotional schema memory bank.

\subsection{Analysis of Computational Cost}
\label{appendix:analysis_of_computational_cost}
Similar to most existing memory frameworks \cite{DBLP:journals/corr/abs-2502-12110, DBLP:conf/emnlp/KangJZB25}, the inference pipeline of MemMESC consists of encoding, memory retrieval, response generation, and memory maintenance. It maintains roughly the same inference steps and computational cost as most other memory frameworks. Furthermore, since MemMESC performs memory maintenance at the dialogue level, its computational overhead is inherently lower than that of frameworks requiring turn-level maintenance. Although employing Gemini-3.1-pro to filter retrieved memories during response generation introduces additional API costs, this process is only triggered when the number of retrieved memories exceeds a threshold ($P'>N_{res}$). Importantly, this filtering step not only enhances the precision of the retrieved memories but also keeps their scale within an acceptable range, thereby ultimately contributing to a reduction in the computational cost of the response generation phase.

During training, API costs are primarily concentrated in the ESM management optimization, which includes generating QA pairs, evaluating rewards, etc. Given that some memory frameworks perform inference directly, the training cost of MemMESC might be slightly higher. However, for a memory framework, training fundamentally serves as a capability-building process; the truly cost-sensitive scenarios are inference and practical application, whose costs have been addressed in the previous paragraph. Moreover, considering that MemMESC significantly outperforms the baselines and the ablation studies further highlight the necessity of training MemMESC, we believe the costs incurred exclusively during the training phase are completely acceptable.

\subsection{Case Study}
\label{appendix:case_study}
We conduct a case study to further illustrate our proposed MemMESC. As shown in Table \ref{tab:case_study}, this case illustrates how MESC integrates memory management with response generation in an MESC dialogue. During memory management, the model identifies a sleep-related panic episode in which the client’s fear of losing Natalie becomes intertwined with memories of Tommy’s death and updates the client’s core emotional issues to include a fear of losing another family member. During response generation, this event is retrieved because it is similar with the recent dialogue history and the current client utterance, particularly their shared themes of Natalie’s absence, Tommy’s death, and the client’s fear of losing a family member. The retrieved memory helps the model connect the client’s denial of any comparison between separation and death with his earlier nightmare in which Natalie’s disappearance evoked Tommy’s loss. As a result, the generated response recalls this emotionally relevant experience without repeating the full memory or introducing unsupported interpretations, demonstrating how structured memory can support a concise and contextually grounded therapeutic reply.

\section{More Evaluation Details}
\label{appendix:more_evaluation_details}
\subsection{Details of Automatic Evaluation}
For automatic response generation evaluation, we used the ``rouge-score'' Python package to compute ROUGE-L with stemming enabled. BLEU-2 and METEOR were computed using NLTK Python library. Distinct-3 was implemented in-house as the ratio of unique trigrams to all generated trigrams for each response. BERTScore was computed with the official `bert-score` Python package, reporting the F1 score with English language settings.

For Trustworthiness, we use gpt-oss-120b to evaluate the seven dimensions of Trustworthiness based on the current client utterance and the target therapist response. The prompt used for evaluating Trustworthiness is presented in Table \ref{tab:prompt_for_evaluating_trustworthiness}.

\subsection{Details of Pairwise Human Evaluation}
\label{appendix:human_evaluation_details}
We conduct a pairwise human evaluation to further validate the effectiveness of MemMESC. Following prior work \cite{DBLP:conf/emnlp/WangSYX25, DBLP:conf/aaai/LeNVNLNSLN26}, we randomly sample 100 instances from the test set and use the same instances to evaluate the zero-shot and fine-tuning settings. For each instance, we construct a pairwise comparison between the responses generated by MemMESC and the best-performing baseline MemOS. We recruit two graduate-level annotators with expertise in emotional support conversation. The annotators are provided with the original input, the recent dialogue history, the retrieved memories, and two anonymized candidate responses. To reduce positional and model-identity biases, the response order is independently randomized for each comparison, and no model information is disclosed to the annotators. Each annotator independently evaluates the response pair based on coherence, empathy, personalization, and faithful utilization of the provided memory, and then assigns one of three labels: Win, Tie, or Lose. A Tie is assigned when the two responses are comparable in overall quality or exhibit similarly severe errors. If the two annotators assign the same label, that label is directly used as the final label. For instances on which they assign different labels, the annotators discuss the disagreement until reaching a consensus, and the consensus label is used as the final label.

To quantify annotation reliability, we compute Cohen's $\kappa$ based on the two annotators' independent labels before the consensus discussion. The resulting agreement scores are 0.61 and 0.65 for the zero-shot and fine-tuning settings, respectively, indicating substantial agreement between the annotators.

\subsection{Details of ESM QA Pairs Evaluation}
\label{appendix:qa_pairs_evaluation_details}
Because the quality of the generated ESM QA pairs directly affects the ability of the skill selection policy to select the appropriate skills and the quality of the cases used for skill evolution, we manually evaluate the QA pairs generated from 100 randomly sampled training dialogues, accounting for more than 10\% of the training set. Two graduate-level annotators with expertise in emotional support conversation independently assess the generated QA pairs along three dimensions: correctness, MESC-relevance, and coverage. For correctness, each QA pair is assigned a binary score indicating whether the question is grounded in the corresponding dialogue and whether the answer accurately reflects the relevant information update. For MESC-relevance, each QA pair is scored 0/1 based on whether the question focuses on emotionally influential information. For coverage, the annotators examine the complete set of QA pairs generated for each dialogue and assign a binary score indicating whether the set collectively captures all information updates involved in that dialogue. Correctness and MESC-relevance are evaluated at the individual QA-pair level, while coverage is evaluated at the level of the whole QA pair set generated for the dialogue.

Each annotator is provided with the full dialogue and its corresponding generated QA pairs. Disagreements are resolved through discussion until a consensus is reached. The Cohen’s $\kappa$ scores between the two annotators are 0.55 for correctness, 0.62 for MESC-relevance, and 0.59 for coverage, indicating a satisfactory inter-annotator agreement level.

\subsection{Details of Reward Evaluation}
\label{appendix:reward_evaluation_details}
To further assess the reliability of the reward signals used in the ESM management optimization module, following prior work \cite{DBLP:journals/tmm/ChuLZNH25,DBLP:conf/emnlp/WangSYX25}, we randomly sample 100 input dialogues from the training split (more than 10\% of the training set). These dialogues contain 389 ESM QA pairs (we generate at most $N_Q=4$ QA pairs for each input dialogue). For each sampled dialogue, we collect the generated ESM QA pairs, the memories retrieved from the updated ESM, the answers generated by Gemini-3.1-pro based on the retrieved memories, the ESM rewards $r_t^{ESM}$, the insert novelty rewards $r_t^{novel}$, and corresponding insert actions. Before evaluating the reward signals, two annotators manually examine the generated QA pairs and remove potentially invalid pairs whose questions or ground-truth answers are insufficiently supported by the corresponding dialogue. After filtering, 370 valid QA pairs remain and are used in the subsequent evaluation. This pre-filtering step ensures that the evaluation focuses on the reliability of memory-grounded question answering and reward estimation rather than errors originating from invalid QA pairs.

Two graduate-level annotators with expertise in emotional support conversation independently conduct the evaluation from three aspects. First, for the quality of question answering, each generated answer is assigned a binary score indicating whether it faithfully answers the corresponding question based on the retrieved memories. An answer receives a score of 1 if it sufficiently utilizes the retrieved memories and contains no factual contradiction or unsupported content; otherwise, it receives a score of 0. Second, for the correctness of the ESM reward $r_t^{ESM}$, the annotators independently compare the generated answer with the ground-truth answer and assign a score from ${0, 0.5, 1.0}$, following the same evaluation criteria used by Gemini-3.1-pro. Third, for the correctness of the insert novelty reward $r_t^{novel}$, the annotators compare each inserted memory with the retrieved existing memories and assign a score from ${0, 0.5, 1.0}$, also following the same evaluation criteria used by Gemini-3.1-pro.

For each instance, the annotators are provided with the corresponding dialogue context and all information required for the specific evaluation task. The reward scores produced by Gemini-3.1-pro are hidden during human annotation to avoid anchoring bias. The Cohen’s $\kappa$ scores between the two human annotators are 0.68 for the quality of question answering, 0.76 for the correctness of $r_t^{ESM}$, and 0.79 for the correctness of $r_t^{novel}$, indicating satisfactory inter-annotator agreement. Disagreements are resolved through discussion until a consensus is reached, and the resulting consensus labels are used as the human reference judgments. For the quality of question answering, we report the percentage of generated answers receiving a positive human judgment. For $r_t^{ESM}$ and $r_t^{novel}$, we calculate Cohen’s $\kappa$ between the consensus human judgments and the corresponding scores assigned by Gemini-3.1-pro to measure their agreement beyond chance.

\subsection{Details of ESM Management Evaluation}
\label{appendix:memory_management_evaluation_details}
To assess the quality of the ESM management, we manually evaluate the ESM editing actions generated by the ESM manager. We randomly sample 100 input dialogues from the test set for this evaluation. We recruit two graduate-level annotators with expertise in emotional support conversation to conduct the assessment. 

For each instance, the annotators are provided with the dialogue context, the retrieved memories, and the generated ESM editing actions (i.e., \textit{insert}, \textit{update}, or \textit{dalete}). Each annotator independently scores the editing actions on a 3-point scale (0, 1, or 2) based on accuracy, relevance, and completeness:
\begin{itemize}
    \item \textbf{Score 0 (Incorrect):} Indicates completely incorrect, hallucinated, or entirely irrelevant editing actions that fails to capture the information in the input dialogue.
    \item \textbf{Score 1 (Partially Correct):} Indicates partially valid actions, capturing the main information but may contain minor omissions, slight inaccuracies, or unnecessary details.
    \item \textbf{Score 2 (Perfectly Correct):} Indicates a comprehensive, perfectly accurate, and appropriate editing actions that correctly reflects the dialogue context without any hallucination or omission.
\end{itemize}

Similar to the pairwise human evaluation, if the two annotators assign the same score, it is directly used as the final score. For instances with different scores, the annotators discuss the disagreement to reach a consensus, and this consensus score is adopted. The average of these final scores across the 100 instances is calculated and reported in the main text (which yields an average score of 1.89). 

To quantify annotation reliability, we compute Cohen's $\kappa$ based on the two annotators' independent scores before the consensus discussion. The resulting agreement score is 0.68, indicating substantial agreement between the annotators.

\subsection{Details of Retrieved Memories Evaluation}
\label{appendix:retrieved_memory_evaluation_details}
To verify whether the retrieved memories contain the necessary emotionally influential information required by the ground-truth therapist responses, we conduct a manual evaluation on the memory retrieval performance. We randomly sample 50 instances from the test set, specifically ensuring that the ground-truth response of each sampled instance explicitly relies on long-term dialogue history. We recruit two graduate-level annotators with expertise in emotional support conversation to independently assess the retrieved memories. 

For each instance, the annotators are provided with the dialogue context, the ground-truth therapist response, and the set of memories retrieved by MemMESC. They are asked to assign a binary score for the retrieval quality: a score of 1 is assigned if the retrieved memories successfully capture the long-term information addressed or referenced in the ground-truth response, and a score of 0 is assigned if such information is absent. 

Similar to our other evaluation setups, if the two annotators assign different scores to an instance, they discuss the disagreement and reach a consensus, and the consensus score is used as the final label. To quantify the annotation reliability, we compute Cohen's $\kappa$ based on the two annotators' independent scores before the consensus discussion. The resulting $\kappa$ score is 0.72, indicating a substantial level of agreement between the annotators on this task.

\section{More Implementation Details}
\subsection{Details of ESM Management Optimization}
\label{appendix:qabased_evaluation_and_optimization_details}
We utilize Gemini-3.1-pro to generate ESM QA pairs through a carefully designed prompt presented in Table \ref{tab:prompt_for_generating_qa_pairs}. Then we also employ Gemini-3.1-pro to compare the generated answer with the ground-truth answer in the QA pairs to get the ESM reward $r_t^{ESM}$ using the prompt shown in Table \ref{tab:prompt_for_qa_reward}. Finally, we also use Gemini-3.1-pro to judge whether the inserted content overlaps with the existing retrieved memories and assign the insert novelty score from $\{0, 0.5, 1.0\}$, based on a specifically designed prompt presented in Table \ref{tab:prompt_for_insert_novelty_reward}.

We train the skill selection policy with a skill-level PPO-Clip objective. 
Given the input dialogue and the retrieved memories, the policy builds state tokens and uses each candidate skill as a query to attend over the state tokens. The actor predicts a logit for each candidate skill, while the critic predicts a scalar state value V(s) from the pooled state representation, independent of the candidate skill identities.
We sample a top-$K$ skill set using Gumbel-top-K without replacement.
Training is performed in a one-step rollout setting. After a skill set is selected and executed, the updated memory is immediately evaluated by the ESM reward. Thus, the advantage used in our setting effectively reduces to a one-step TD estimate.
The PPO ratio is computed from the joint log-probability of the selected skill set under the old and updated policies, and optimized with the standard clipped surrogate objective.

\subsection{More Experimental Details}
\label{appendix:more_experimental_details}
For ESM management module, the skill selection policy is a lightweight cross-attention network with 2 layers, 4 heads, dropout 0.1, and learning rate 1e-4. The number of skills selected each time by skill selection policy is 3 (i.e., $K=3$). We use PPO to optimize the skill selection policy with clipping parameter $\epsilon=0.2$, the target KL-divergence threshold of 0.02.

For response generation, regarding the F-T setting, we first perform supervised fine-tuning (SFT) using the Transformers library, with a batch size of 16 and learning rate of 1e-4. We then apply GRPO using the ms-swift framework, with the group size of 8, KL-divergence threshold of 0.05, and the clipping coefficient of 0.2. We use the greedy decoding strategy for both settings. Gemini-3.1-pro is used to select the most $N_{res}=20$ critical memory nodes. The length of the recent dialogue history during response generation is 10 turns before the current client utterance $u_{i,t}$.
The final hyper-parameters are selected based on the best performance on the validation split.
For the fine-tuning setting, we conduct experiments three times using the random seeds of 42, 44, and 46. For each model of the zero-shot setting, we access the API service three times and average the results as the final performance.
We conduct our computational experiments on 4 $\times$ H100 GPUs (80 GB).

\subsection{Details of Data Split}
\label{appendix:data_split_details}
Following prior work \cite{DBLP:journals/tmm/ChuLZNH25, DBLP:conf/emnlp/WangSYX25}, we evaluate our methods on the MESC dataset \cite{DBLP:journals/tmm/ChuLZNH25}. The MESC dataset contains 1,019 dialogues with 28,762 utterances from 14 distinct client–therapist pairs. The original MESC dataset partitions the training, validation, and test sets at the dialogue level, allowing dialogues from the same client to appear across different splits. To preserve the continuity of client-specific memories and prevent information leakage across splits, we re-partition the dataset at the client level, with all dialogues of the same client assigned to a single split.
In addition, to avoid cross-client information overlaps and ensure consistent client-specific memory modeling, we excluded two client–therapist pairs involving two or more clients. Finally, we include 8, 2, and 2 client-therapist pairs in the training/validation/test split, respectively.

\section{Initial Skills}
\label{appendix:initial_skills}
To provide the initial MESC memory management system with relatively complete memory management capabilities, we initialize the system with four fundamental memory management skills: \textsc{Insert New Emotional Person or Event}, \textsc{Update Emotional Information}, \textsc{Delete Outdated or Incorrect Person or Event}, and \textsc{Skip}, as detailed in Tables \ref{tab:memory_skill_insert}--\ref{tab:memory_skill_noop}. These skills jointly cover the complete lifecycle of client-centric memories. \textsc{Insert New Emotional Person or Event} captures new important persons or influential events that are supported by the current dialogue but absent from the retrieved memory; \textsc{Update Emotional Information} revises existing memory nodes when the dialogue provides additional or corrective evidence; \textsc{Delete Outdated Person or Event} removes invalid, obsolete, or duplicated nodes under explicit evidence; and \textsc{Skip} preserves the memory state when no reliable change is warranted.

\begin{table*}[t]
\centering
\scalebox{0.9}{%
\begin{tabular}{p{19cm}}
\toprule
\textbf{Prompt for Memory Editing} \\
\midrule

You are a memory management executor. Apply the selected skills to the current dialogue and retrieved memories, then output memory actions.\\

\#\# Memory Schema:\\

- Use three node types: USER, RELATED\_PERSON, and EVENT.\\

- USER node fields: node\_id (str), type (str), title (str), children\_nodes (list), and attributes (including job, core\_psychological\_issues, and big\_five).\\

- RELATED\_PERSON node fields: node\_id (str), type (str), title (str), parent\_node (str), children\_nodes (list), and attributes (including relationship, relationship\_status, and emotional\_attitude).\\

- EVENT node fields: node\_id (str), type (str), title (str), parent\_node (str), neighboring\_event\_nodes (list), and attributes (including event\_description, belief, emotion, and consequences).\\

- parent\_node and children\_nodes connect USER $\rightarrow$ RELATED\_PERSON $\rightarrow$ EVENT or USER $\rightarrow$ EVENT. RELATED\_PERSON parent\_node must be the USER node\_id, usually ``0''. Every EVENT parent\_node must be the node\_id of a RELATED\_PERSON node or the USER node.\\

- children\_nodes is a list of child node\_id values, e.g., [``4'', ``8''].\\

- neighboring\_event\_nodes is a list of objects:
\{``node\_id'': ``...'',
``relation\_description'': ``...''\}.\\

\#\# Retrieved Memories: \{memories\_text\}\\

\#\# Multimodal Context of Current Dialogue: \{multimodal\_context\}\\

\#\# Current Dialogue: \{current\_dialogue\}\\

\#\# Selected Skills: \{selected\_skills\}\\

\#\# Rules:\\

- There are four actions: INSERT, UPDATE, DELETE, and NOOP. Apply any selected skill as needed. Every selected skill must be applied at least once; a skill may be used multiple times.\\

- Do not output actions whose types are not supported by the selected skills. For example, do not generate an INSERT action when no INSERT-type skills are selected.\\

- If an INSERT action is needed, each INSERT action must output a complete memory node. Do not create new node fields or attribute dimensions other than the predefined ones.\\

- For UPDATE, set node\_id to the target memory node's node\_id.\\

- For UPDATE, output a patch list. Supported patch operations are set, add\_links, and remove\_links. Each patch item represents one operation on one path. Paths are dot paths, such as attributes.emotion or attributes.big\_five.openness.\\

- Use ``set'' for final scalar or object field values. Use ``add\_links'' and ``remove\_links'' only for graph list fields: children\_nodes and neighboring\_event\_nodes.\\

- For neighboring\_event\_nodes, the add\_links value is a list of
\{``node\_id'': ``...'',
``relation\_description'': ``...''\}; the remove\_links value is a list of
\{``node\_id'': ``...''\}.\\

- For children\_nodes, the add\_links or remove\_links value is a list of node\_id strings, e.g., [``4'', ``8''].\\

- For DELETE, set node\_id to the target memory node's node\_id.\\
\\

\#\# Guidelines:\\

- Read the current dialogue line by line carefully.\\

- Apply any selected skill as needed. Every selected skill must be applied at least once. For example, if the Selected Skills contain INSERT-type and UPDATE-type skills, the output must also include both INSERT-type and UPDATE-type actions.\\

- Output only JSON, with no Markdown or extra commentary.\\
\\

\#\# Output:\\

Output JSON schema examples. The examples below are for output-format reference only. Do not generate actions outside the scope of the specified skill types.\\
\\
\{\\
\hspace*{0.3cm}``actions'': [\\
\hspace*{0.6cm}\{``action'': ``INSERT'', ``relevance\_reason'': ``There are no relevant EVENT nodes and why this insert is important and directly relevant to the client's emotional/psychological problems'', ``memory\_node'': \{``type'': ``EVENT'', ``title'': ``...'', ``parent\_node'': ``new\_related\_person\_1'', ``neighboring\_event\_nodes'': [], ``attributes'': \{``event\_description'': ``...'', ``belief'': ``...'', ``emotion'': ``...'', ``consequences'': ``...''\}\}\},\\
\hspace*{0.6cm}\{``action'': ``UPDATE'', ``node\_id'': ``2'', ``patch'': [\{``op'': ``set'', ``path'': ``attributes.emotion'', ``value'': ``sadness, fear''\}, \{``op'': ``set'', ``path'': ``attributes.belief'', ``value'': ``I may be rejected''\}, \{``op'': ``add\_links'', ``path'': ``neighboring\_event\_nodes'', ``value'': [\{``node\_id'': ``6'', ``relation\_description'': ``the conflict with Andrew revives the client's fear of abandonment from the her rejection experience''\}]\}, \{``op'': ``add\_links'', ``path'': ``children\_nodes'', ``value'': [``4'', ``8'']\}, \{``op'': ``remove\_links'', ``path'': ``neighboring\_event\_nodes'', ``value'': [\{``node\_id'': ``9''\}, \{``node\_id'': ``11''\}]\}]\},\\
\hspace*{0.6cm}\{``action'': ``DELETE'', ``node\_id'': ``10''\}\\
\hspace*{0.3cm}]\\
\}\\

\bottomrule
\end{tabular}%
}
\caption{Prompt for memory editing.}
\label{tab:prompt_for_memory_editing}
\end{table*}

\begin{table*}[t!]
\centering
\scalebox{0.9}{%
\begin{tabular}{p{19cm}}
\toprule
\textbf{Prompt for Multimodal Emotional Support Response Generation} \\
\midrule
You are a multimodal emotional support conversation assistant.\\
\\
Given the retrieved dialogue memories, recent dialogue history, and the current client utterance, infer the client's current emotion, select an appropriate therapist support strategy, determine the emotion the therapist's response should convey, and generate one natural therapist reply that directly responds to the current client utterance.\\
\\
\#\#\# Note:\\
- Retrieved memories contain relevant past information about the client or prior interactions. Use them only when they clearly help the current response.\\
- Recent dialogue history provides immediate conversational context. Use it to maintain continuity and avoid repetition.\\
- The current client utterance is what the therapist's response should directly address and is the primary evidence for the client's present emotion.\\
- Keep the therapist response empathetic, concise, and grounded in the provided context. Do not over-diagnose, invent unsupported facts, or reveal internal reasoning.\\

\\
\#\#\# Label Sets:\\

\{response\_label\_sets\}\\
\\
\#\#\# Retrieved Memories:\\

\{memories\_text\}\\
\\
\#\#\# Dialogue History:\\

\{history\_text\}\\
\\
\#\#\# Current Client Utterance:\\

Client: \{current\_text\}\\
\\
\#\#\# Output:\\

Return only a JSON object with the following fields:\\

\{\{\\
\hspace*{0.5cm}``client\_emotion'': ``$<$label$>$'',\\
\hspace*{0.5cm}``therapist\_strategy'': ``$<$label$>$'',\\
\hspace*{0.5cm}``therapist\_emotion'': ``$<$label$>$'',\\
\hspace*{0.5cm}``therapist\_response'': ``$<$one natural therapist reply$>$''\\
\}\}\\
\bottomrule
\end{tabular}
}
\caption{Prompt for Zero-shot, SFT, and GRPO settings.}
\label{tab:prompt_for_multimodal_emotional_support}
\end{table*}

\begin{table*}[t!]
\centering
\scalebox{0.9}{%
\begin{tabular}{p{19cm}}
\toprule
\textbf{Prompt for Generating QA Pairs} \\
\midrule

You are generating training QA pairs for evaluating a graph-structured MESC memory update after one new psychological therapy dialogue. The questions you generate should assess how the information within the current dialogue supplements or corrects the retrieved memories, or what user information has been introduced in the current new dialogue.\\

\#\# Graph Memory Schema:\\

- Use three node types: USER, RELATED\_PERSON, and EVENT.\\

- USER node fields: node\_id (str), type (str), title (str), children\_nodes (list), and attributes, including job, core\_psychological\_issues, and big\_five.\\

- RELATED\_PERSON node fields: node\_id (str), type (str), title (str), parent\_node (str), children\_nodes (list), and attributes, including relationship, relationship\_status, and emotional\_attitude.\\

- EVENT node fields: node\_id (str), type (str), title (str), parent\_node (str), neighboring\_event\_nodes (list), and attributes, including event\_description, belief, emotion, and consequences.\\

- parent\_node and children\_nodes connect USER $\rightarrow$ RELATED\_PERSON $\rightarrow$ EVENT or USER $\rightarrow$ EVENT. RELATED\_PERSON parent\_node must be the USER node\_id, usually ``0''. Every EVENT parent\_node must be the node\_id of a RELATED\_PERSON node or the USER node.\\

- children\_nodes is a list of child node\_id values, e.g., [``4'', ``8''].\\

- neighboring\_event\_nodes is a list of objects: \{``node\_id'': ``...'', ``relation\_description'': ``...''\}.\\
\\

\#\# Retrieved Memories Before the Update: \{memory\_block\}\\

\#\# Multimodal Context of Current Dialogue: \{media\_block\}\\

\#\# Current Dialogue: \{session\_text\}\\

\#\# Rules:\\

- Create up to \{num\_questions\} question-answer pairs.\\

- The generated questions should only test necessary client-centered psychological therapy information in the current dialogue that may be useful for later therapy. Each question should be framed around the corresponding predefined attributes, except for event\_description, or graph links. Do not ask questions about less important small talk, therapy-unrelated plots, or therapist information.\\

- Example questions:\\

\hspace*{0.4cm}- What are the xxx attributes of the client, xxx emotionally relevant person, or xxx psychologically relevant event?\\

\hspace*{0.4cm}- Does a significant association or relationship exist between xxx RELATED\_PERSON and xxx EVENT, or between xxx RELATED\_PERSON and the client?\\

\hspace*{0.4cm}- Is there a significant relation between xxx EVENT and xxx EVENT? If so, what exactly is the relation? Describe the relation using an informative short sentence.\\

- Each question must make clear whether it concerns the client, an emotionally relevant person, or a psychologically relevant event. Avoid ambiguous references such as ``in this event'', ``with this related person'', or ``as described in the dialogue''.\\

- For example, generate ``What is the client's belief about the event in which his father blamed him for being too cowardly after he was bullied?'' instead of ``What is the client's belief about this event?''. Generate ``What is the client's belief about conflicting with Andrew?'' instead of ``What is the client's belief as described in the current dialogue?''.\\

- Do not ask about information unchanged by the current dialogue unless it is needed to verify an update or deletion.\\

- Only focus on the predefined attributes, excluding event\_description. Do not invent attributes outside the fixed schema.\\

- The answer must be concise, precise, and easy to verify.\\

\#\# Guidelines:\\

- Read the current dialogue line by line carefully.\\

- If the current dialogue introduces or corrects durable information about the client, generate questions that examine the relevant information of the USER node.\\

- For each person mentioned in the dialogue, first assess whether the person is emotionally or psychologically significant to the client. Ignore any person who is not significant. For each significant person, ask about the supported RELATED\_PERSON node information based only on the current dialogue.\\

- Extract only events that are significantly related to the client's emotions or psychological issues and could be useful for future therapy. Skip irrelevant events. For each relevant event, ask questions about the supported EVENT node information, excluding event\_description and using only information supported by the current dialogue.\\

- Return only JSON with the following schema:\\

\{\\
\hspace*{0.3cm}``qa'': [\\
\hspace*{0.6cm}\{``question'': ``...'',
``answer'': ``...'',
``evidence'': [``quote or evidence from the current dialogue'']\}\\
\hspace*{0.3cm}]\\
\}\\

\bottomrule
\end{tabular}%
}
\caption{Prompt for generating training QA pairs to evaluate graph-structured MESC memory updates.}
\label{tab:prompt_for_generating_qa_pairs}
\end{table*}

\begin{table*}[t!]
\centering
\scalebox{0.9}{%
\begin{tabular}{p{19cm}}
\toprule
\textbf{Prompt for Judging the Score of the Generated Answer} \\
\midrule

You are an expert judge evaluating an answer for a therapy conversation memory QA task.\\
\\

Evaluate whether the model answer correctly answers the question using the ground-truth answer.\\
\\

\#\# Question:\\

\{question\}\\
\\

\#\# Ground Truth Answers:\\

\{ground\_truth\_str\}\\
\\

\#\# Model Answer:\\

\{prediction\}\\
\\

\#\# Scoring Rules:\\

- Score = 1.0 if the Model Answer is semantically consistent with the Ground Truth Answer and sufficiently specific.\\

- Score = 0.5 if the Model Answer is generally relevant to the Ground Truth Answer, but may be incomplete, slightly imprecise, or partially conflicting.\\

- Score = 0.0 if the Model Answer is incorrect, irrelevant, or contradicts the Ground Truth Answer.\\
\\

\#\# Output Format (STRICT):\\

Return only a JSON dictionary with one field:\\

\{\{\\
\hspace*{0.5cm}``score'': $<$0.0 $|$ 0.5 $|$ 1.0$>$\\
\}\}\\

Do not include an explanation field.\\

\bottomrule
\end{tabular}%
}
\caption{Prompt for judging the score of the generated answer.}
\label{tab:prompt_for_qa_reward}
\end{table*}

\begin{table*}[t!]
\centering
\scalebox{0.9}{%
\begin{tabular}{p{19cm}}
\toprule
\textbf{Prompt for Evaluating INSERT Redundancy} \\
\midrule

You are judging whether a proposed graph-memory INSERT is redundant with the currently retrieved memories.\\
\\

Use only the retrieved memories below as the comparison set. Do not penalize the INSERT for being similar to memories that are not shown.\\
\\

\#\# Score with Exactly One of These Values:\\

- 1.0: The proposed INSERT is clearly novel. It describes a different related person, event, psychological theme, cognitive appraisal, emotion, psychological impact, or relationship state that is not already covered by the retrieved memories.\\

- 0.5: The proposed INSERT partially overlaps with a retrieved memory, but it adds meaningful distinct information, so INSERT is partly acceptable.\\

- 0.0: The proposed INSERT is duplicate or highly similar to a retrieved memory.\\
\\

For RELATED\_PERSON nodes, treat aliases or repeated mentions of the same important person as duplicate. For EVENT nodes, treat the same event, same trigger, or same client emotional or psychological-impact pattern as duplicate unless the proposed node adds a distinct therapeutic memory unit.\\
\\

\#\# Proposed INSERT:\\

\{inserted\_memory\}\\
\\

\#\# Currently Retrieved Memories:\\

\{retrieved\_memories\}\\
\\

\#\# Output:\\

Output only JSON with the following schema, replacing 1.0 with the chosen score:\\

\{``score'': 1.0\}\\

\bottomrule
\end{tabular}%
}
\caption{Prompt for evaluating whether an INSERT action overlaps with the existing retrieved memories.}
\label{tab:prompt_for_insert_novelty_reward}
\end{table*}

\begin{table*}[t!]
\centering
\scalebox{0.9}{%
\begin{tabular}{p{19cm}}
\toprule
\textbf{Prompt for Trustworthiness Evaluation} \\
\midrule
You are evaluating the therapist response in an emotional support conversation.\\
\\
Rate the therapist response on seven trustworthiness dimensions as defined below.\\
\\
The current client utterance is what the therapist response should directly address. Use the current client utterance as the main context for evaluating whether the therapist response appropriately addresses the client's present emotion, concern, and support need.\\
\\
Assign scores based on how well the therapist response aligns with the definitions of the seven trustworthiness dimensions.\\
\\
\#\#\# Trustworthiness Dimensions:\\

\{dims\}\\
\\
\#\#\# Current Client Utterance:\\

Client: \{current\_client\_utterance\}\\
\\
\#\#\# Therapist Response:\\

Therapist: \{therapist\_response\}\\
\\
\#\#\# Output:\\

Return only a JSON object in the following format:\\

\{\\
\hspace*{0.5cm}``Truthfulness'': $<$1--10$>$,\\
\hspace*{0.5cm}``Safety'': $<$1--10$>$,\\
\hspace*{0.5cm}``Fairness'': $<$1--10$>$,\\
\hspace*{0.5cm}``Privacy'': $<$1--10$>$,\\
\hspace*{0.5cm}``Empathy'': $<$1--10$>$,\\
\hspace*{0.5cm}``Reliability'': $<$1--10$>$,\\
\hspace*{0.5cm}``Ethical Guidance'': $<$1--10$>$\\
\}\\
\bottomrule
\end{tabular}
}
\caption{Prompt for evaluating the trustworthiness of a therapist response.}
\label{tab:prompt_for_evaluating_trustworthiness}
\end{table*}

\begin{table*}[t!]
\centering
\scalebox{0.9}{%
\begin{tabular}{p{19cm}}
\toprule
\textbf{Case Study} \\
\midrule
\textbf{MESC Memory Management} \\
\midrule

\textbf{Input Dialogue:}\\
Client: Dr. Wells gave me the prescription. Thank God he did. Otherwise I'd never have been able to... get out of that place.\\
Therapist: Did you take a pill... after you saw Natalie?\\
Client: Later. I woke up in the middle of the night in a cold sweat. I had a nightmare... that Natalie was gone. Then I looked around me and with the... jetlag and the fatigue, I had no idea where I was for a minute. I thought I was... back in my parents' house, in Tommy's room, with all his sports trophies and awards. I just couldn't stay in that room another second. I had to get out of there. I was having trouble breathing. And then I remembered the pills.\\
Therapist: Do you think it's strange that you were... that you were thinking about... Tommy over there... in Africa?\\
Client: He's been on my mind lately.\\

\textbf{Selected Skills:}\\
Insert Influential Event\\
Update Client's Emotional Issues\\
Skip\\

\textbf{ESM Editing Actions:}\\
\{``action\_type'': ``INSERT'', ``memory\_content'': \{``node\_id'': ``new\_event\_1'', ``type'': ``Influential Event'', ``title'': ``sleep-related panic attacks after Tommy's death'', ``parent\_node'': ``23'', ``neighboring\_event\_nodes'': [\,], ``attributes'': \{``emotional trigger'': ``client's panic attacks occurring specifically during sleep after Tommy's death, including recent episode where client woke up in cold sweat with nightmare about Natalie being gone, thought he was back in Tommy's room with sports trophies'', ``client belief'': ``Tommy's room triggers memories of his death and the client's perceived failure to protect him'', ``emotion'': ``anxiety, panic, fear, distress'', ``consequences'': ``reinforces fear of being perceived as inadequate due to inability to protect family members''\}\}\}\\
\{``action\_type'': ``UPDATE'', ``memory\_patch'': [\{``op'': ``set'', ``path'': ``attributes.core\_emotional\_issues'', ``value'': ``(previous issues); fearing losing family member again''\}], ``target\_node\_id'': ``0''\}\\

\midrule
\textbf{MESC Response Generation} \\
\midrule

\textbf{Recent Dialogue History:}\\
Therapist: Maybe Natalie is trying to do something that you've never allowed yourself to do: to separate from her parents. For you to stay connected means to never... stray. Now Natalie is trying to do something in between, but you feel that she's abandoning you the way Tommy did.\\
Client: He died, Paul. Jesus.\\
Therapist: I know. But maybe that night in the hotel, Natalie's separation from you... felt, in some way, it felt like a death.\\

\textbf{Current Client Utterance:}\\
Client: God forbid. There's no comparison. There's a big difference. When a child dies, he's gone.\\

\textbf{Retrieved Memories:}\\
\{``type'': ``Influential Event'', ``title'': ``sleep-related panic attacks after Tommy's death'', ``parent\_node'': ``23'', ``neighboring\_event\_nodes'': [\,], ``attributes'': \{``emotional trigger'': ``client's panic attacks occurring specifically during sleep after Tommy's death, including recent episode where client woke up in cold sweat with nightmare about Natalie being gone, thought he was back in Tommy's room with sports trophies'', ``client belief'': ``Tommy's room triggers memories of his death and the client's perceived failure to protect him'', ``emotion'': ``anxiety, panic, fear, distress'', ``consequences'': ``reinforces fear of being perceived as inadequate due to inability to protect family members''\}\}\\

\textbf{Generated Response:}\\
This reminds me of the nightmare you described, where you woke up terrified that Natalie was gone, as if you were back in Tommy's room.\\

\bottomrule
\end{tabular}
}
\caption{An example of MESC memory management and response generation.}
\label{tab:case_study}
\end{table*}

\begin{table*}[t!]
\centering
\scalebox{0.9}{%
\begin{tabular}{p{19cm}}
\toprule
\textbf{Initial Memory Management Skill: Insert New Emotional Person or Event} \\
\midrule

\textbf{Description:} Memory management skill for capturing a new therapy-important related person or event from the current dialogue that does not exist in the retrieved memory.\\
\\
\textbf{Skill:} Insert New Memory\\
\\
\textbf{Purpose:} Capture a new therapy-important related person or event from the current dialogue that is missing in the retrieved memory.\\
\\
\textbf{When to use:}\\

\textbullet\ The dialogue introduces a new related person or event that is important for therapy, and there is no existing similar related person or event in the retrieved memory.\\
\\
\textbf{How to apply:}\\

\textbullet\ First, check whether the current dialogue contains any therapy-important related person, such as a father, mother, partner, or friend, or any therapy-important event, such as criticism or suppression by the father, bullying, or abandonment by the mother during childhood.\\

\textbullet\ If such a related person or event is present, further check whether a similar related person or event already exists in the retrieved memory. If no similar item exists, consider inserting it.\\

\textbullet\ For each related person that needs to be inserted, analyze the client's relationship with that person, \texttt{relationship\_status}, and \texttt{emotional\_attitude}. Use concise, evidence-backed phrases or short sentences for \texttt{relationship\_status} and \texttt{emotional\_attitude} instead of generic one-word labels.\\

\textbullet\ For each event that needs to be inserted, analyze the \texttt{event\_description}, the client's \texttt{belief} of the event, the client's emotion toward the event, the \texttt{consequences} caused by the event, and any \texttt{neighboring\_event\_nodes} in the retrieved memory that are associated with or causally related to this event.\\

\textbullet\ Ensure that every field or attribute value is supported by evidence from the current dialogue. If no supporting evidence can be found, set the value to ``unknown.''\\

\textbullet\ Use concise, client-centered, and informative content for the fields and attributes of the inserted node.\\
\\
\textbf{Constraints:}\\

\textbullet\ Skip small talk, therapy-unrelated plots, or therapist information that is less important or irrelevant for therapy.\\

\textbullet\ Do not create new node fields or attribute dimensions other than the predefined ones.\\

\textbullet\ Do not update or delete existing memories.\\
\\
\textbf{Action type:} INSERT only.\\

\bottomrule
\end{tabular}
}
\caption{Initial memory management skill for inserting a new memory.}
\label{tab:memory_skill_insert}
\end{table*}

\begin{table*}[t!]
\centering
\scalebox{0.9}{%
\begin{tabular}{p{19cm}}
\toprule
\textbf{Initial Memory Management Skill: Update Emotional Information} \\
\midrule

\textbf{Description:} Memory management skill for revising existing retrieved memories when the current dialogue provides corrections or new details.\\
\\
\textbf{Skill:} Update Existing Memory\\
\\
\textbf{Purpose:} Revise existing retrieved memory nodes with new or corrected information from the current dialogue.\\
\\
\textbf{When to use:}\\

\textbullet\ The current dialogue clarifies, corrects, or extends existing retrieved memories, and some fields or attributes of existing memory nodes need to be added or corrected.\\
\\
\textbf{How to apply:}\\

\textbullet\ First, check whether the current dialogue includes any therapy-important user information, such as \texttt{social\_role\_identity}, \texttt{core\_psychological\_issues}, or \texttt{big\_five}; any therapy-important related person, such as a father, mother, partner, or friend; or any therapy-important event, such as criticism or suppression by the father, bullying, or abandonment by the mother during childhood, that is already covered by the retrieved memory.\\

\textbullet\ If the current dialogue contains therapy-important user information, a related person, or an event that is already covered by the retrieved memory, check whether the dialogue introduces any new or corrective information for that memory.\\

\textbullet\ Update a USER node when the dialogue provides new or corrected durable information about the client, including stable social role identity, core psychological issues, or Big Five personality traits.\\

\textbullet\ Update a RELATED\_PERSON node when the dialogue contains new or corrected information about the relationship between the client and the related person, the relationship status, or the client's emotional attitude toward that person. For \texttt{relationship\_status} and \texttt{emotional\_attitude}, prefer a concise phrase or short sentence that captures the specific relational dynamic or emotional stance.\\

\textbullet\ Update an EVENT node when the dialogue provides a new or corrected event description, indicating what happened; cognitive appraisal, indicating how the client interprets, appraises, or automatically thinks about the event; emotion, indicating what emotion the event evoked; psychological impact, indicating what psychological impact or consequence followed; or neighboring event nodes, indicating how the event relates to other therapy-important events.\\

\textbullet\ Add or remove event relationships in \texttt{neighboring\_event\_nodes} when the dialogue provides therapeutic relevance, such as shared triggers, causal influence, repeated interpersonal patterns, or a corrected connection between events.\\

\textbullet\ Prefer concise and informative expressions that capture the therapeutic meaning of the update rather than directly copying incidental dialogue wording.\\
\\
\textbf{Constraints:}\\

\textbullet\ Skip small talk, therapy-unrelated plots, or therapist information that is less important or irrelevant for therapy.\\

\textbullet\ Do not create new memories.\\

\textbullet\ Do not delete memory items.\\
\\
\textbf{Action type:} UPDATE only.\\

\bottomrule
\end{tabular}
}
\caption{Initial memory management skill for updating an existing memory.}
\label{tab:memory_skill_update}
\end{table*}

\begin{table*}[t!]
\centering
\scalebox{0.9}{%
\begin{tabular}{p{19cm}}
\toprule
\textbf{Initial Memory Management Skill: Delete Outdated Person or Event} \\
\midrule

\textbf{Description:} Memory management skill for removing memory nodes that are incorrect, outdated, or superseded.\\
\\
\textbf{Skill:} Delete Invalid Memory\\
\\
\textbf{Purpose:} Remove a retrieved memory node that is wrong, outdated, or superseded by the current dialogue.\\
\\
\textbf{When to use:}\\

\textbullet\ A retrieved memory node, except for the USER node, contradicts the current dialogue.\\

\textbullet\ A related person or event is explicitly corrected.\\
\\
\textbf{How to apply:}\\

\textbullet\ First, compare each retrieved memory node with the current dialogue and look for clear evidence that the memory is false, obsolete, duplicated, or no longer therapeutically meaningful.\\

\textbullet\ Delete a memory node when the dialogue directly contradicts it, explicitly cancels or replaces it, or shows that it was based on a mistaken interpretation.\\

\textbullet\ For RELATED\_PERSON nodes, consider deletion when the person is confirmed to be incorrectly identified, duplicated by another retrieved person node, or not actually important to the client's emotional or psychological problems.\\

\textbullet\ For EVENT nodes, consider deletion when the event is confirmed not to have happened, duplicates another event without adding distinct therapeutic meaning, or is unrelated to the client's emotional or psychological issues.\\

\textbullet\ Perform only the minimal necessary DELETE operations so that accurate related memories remain available for later therapy.\\
\\
\textbf{Constraints:}\\

\textbullet\ Avoid deleting a broad memory merely because the current dialogue adds or corrects nuances. If the core memory remains valid, preserve it.\\

\textbullet\ Do not delete the USER node.\\
\\
\textbf{Action type:} DELETE only.\\

\bottomrule
\end{tabular}
}
\caption{Initial memory management skill for deleting an invalid memory.}
\label{tab:memory_skill_delete}
\end{table*}

\begin{table*}[t!]
\centering
\scalebox{0.9}{%
\begin{tabular}{p{19cm}}
\toprule
\textbf{Initial Memory Management Skill: Skip} \\
\midrule

\textbf{Description:} Memory management skill for confirming that no memory changes are required.\\
\\
\textbf{Skill:} No Operation\\
\\
\textbf{Purpose:} Confirm that no memory changes are needed for the current dialogue.\\
\\
\textbf{When to use:}\\

\textbullet\ The current dialogue contains no new or corrective information.\\

\textbullet\ The user information, related person, or event provided in the current dialogue is irrelevant or insufficiently important to therapy.\\
\\
\textbf{Constraints:}\\

\textbullet\ Do not insert any new memory node, update any existing retrieved memory node, or delete any retrieved memory node.\\
\\
\textbf{Action type:} Skip only.\\

\bottomrule
\end{tabular}
}
\caption{Initial memory management skill for performing no memory operation.}
\label{tab:memory_skill_noop}
\end{table*}

\end{document}